\documentclass{article}

\usepackage{microtype}
\usepackage{graphicx}
\usepackage{subcaption}
\usepackage{booktabs}
\usepackage{array}
\usepackage{xcolor}
\definecolor{b2dTeal}{HTML}{146D70}
\definecolor{b2dRed}{HTML}{A53B35}

\usepackage{xurl}
\usepackage{hyperref}

\usepackage[preprint]{icml2027}
\hypersetup{pdfsubject={Preprint}}
\usepackage{inconsolata}

\usepackage{amsmath}
\usepackage{amssymb}
\usepackage{mathtools}
\usepackage{amsthm}

\usepackage[capitalize,noabbrev]{cleveref}

\theoremstyle{plain}

\theoremstyle{definition}

\theoremstyle{remark}

\usepackage[textsize=tiny]{todonotes}

\icmltitlerunning{How General-Purpose Agents Share Control with Driving Models}

\begin{document}

\twocolumn[
  \icmltitle{\texorpdfstring{DriveSys$^2$}{DriveSys2}: How General-Purpose Agents\texorpdfstring{\\}{ }Share Control with Driving Models}

  \icmlsetsymbol{equal}{*}

  \begin{icmlauthorlist}
    \icmlauthor{Zhiliu Liu}{sjtu,sii,equal}
    \icmlauthor{Qifeng Li}{sjtu,bza,equal}
    \icmlauthor{Yuxuan Yang}{bupt}
    \icmlauthor{Xiaosong Jia}{fudan}
    \icmlauthor{Junchi Yan}{sjtu,sii}
  \end{icmlauthorlist}

  \icmlaffiliation{sjtu}{Shanghai Jiao Tong University}
  \icmlaffiliation{sii}{Shanghai Innovation Institute}
  \icmlaffiliation{bza}{Beijing Zhongguancun Academy}
  \icmlaffiliation{bupt}{Beijing University of Posts and Telecommunications}
  \icmlaffiliation{fudan}{Fudan University}

  \icmlcorrespondingauthor{Junchi Yan}{yanjunchi@sjtu.edu.cn}

  \icmlkeywords{Autonomous Driving, Multimodal Agents, Closed-Loop Planning, Adaptive Control Sharing}

  \vskip 0.3in
]

\printAffiliationsAndNotice{\icmlEqualContribution}

\begin{abstract}
Recent advances in multimodal reasoning and tool use have spurred efforts to apply general-purpose agents directly to decision-making in the physical world. In autonomous driving, an agent may need to change a vehicle's path while retaining a trained driving model's ability to respond to traffic along it. We introduce \textbf{DriveSys$^2$}, a framework in which a \emph{System 2} agent decides which aspects of motion to control and which to leave to a frozen \emph{System 1} driving model. The model continues to react to new observations between agent decisions. Across three benchmarks, we evaluate DriveSys$^2$ with four System~2 agents and four frozen System~1 driving models. On Bench2Drive v0.0.3 (220 routes), GPT-6.3 Astra with SimLingo achieves a Driving Score of \textbf{96.96}, preserving 147 of SimLingo's 150 successful routes and adding 55. On 193 routes, the agent uses full delegation, shared control, and takeover within the same drive. With DrivoR, the same agent raises HUGSIM HD-Score from 32.53 to \textbf{67.49}. We also examine why the one-shot planning setting of NAVSIM v2 cannot capture how frontier agents use feedback to revise their plans during execution.
\end{abstract}

\section{Introduction}
\label{sec:intro}

Frontier agents built on general-purpose foundation models can pursue long-horizon goals in software engineering and computer use by observing the consequences of their actions and revising their plans \citep{swe,osworld}. In the physical world, closed-loop planning also requires agents to anticipate how their commands will translate into motion and to correct deviations during execution. In driving and manipulation, events that unfold between successive agent decisions can demand precise, immediate responses. A common approach in robotics pairs a deliberative \emph{System 2} (sys2) for planning with a fast, reactive \emph{System 1} (sys1) for sensorimotor control \citep{shi2025hi,chen2025fast}. In end-to-end autonomous driving, however, sys1 is itself a planner. A trained driving model already decides where to go and how fast to travel \citep{dt,simlingo}. A general-purpose agent equipped with spatial reasoning and planning tools can make many of the same decisions \citep{lampilot,planagent}. \emph{When both systems can plan motion, which decisions should the sys2 agent leave to the sys1 model}?

Part of the value of a driving model lies in decisions it has yet to make. Suppose the sys2 agent chooses a path that the sys1 model would not have taken. The agent could adopt the speed profile that sys1 proposes now or let sys1 continue to adjust speed along the new path. Both choices may produce the same initial command. If traffic slows a moment later, delegation lets sys1 brake in response to information that neither system had when sys2 chose the path. By choosing a new path, sys2 expands the range of situations in which sys1 can apply its learned responses. In turn, those responses let sys2 pursue plans whose execution depends on events it cannot predict. The square in \textbf{DriveSys$^2$} captures the \emph{multiplicative potential} of this relationship. Each new sys2 strategy can draw on a repertoire of learned sys1 responses, and each of those responses can support many different sys2 strategies.

The division of control can change even when the driving objective stays the same. During a detour, the sys2 agent may need to override steering while leaving sys1 free to brake for oncoming traffic. Once the vehicle clears the obstruction, the agent can return steering to the sys1 model while imposing a temporary speed cap. These examples illustrate the two forms of shared control on Bench2Drive \citep{bench}, \emph{path override} and \emph{speed modulation} (\cref{fig:drivesys2}). At each review in DriveSys$^2$, sys2 chooses among full delegation to the frozen sys1 model, shared control, and full takeover. In all three modes, sys2 also decides when to reconsider that choice. Even during a takeover, sys1 continues to update its proposal from new observations. To judge when to return control, the sys2 agent maintains its maneuver objective across reviews and assesses progress through visual observations and measured vehicle motion. When needed, it can inspect the scene in greater detail and preview how the vehicle would execute a candidate plan.

Preserving a driving model's successes need not mean leaving it in control throughout a drive. On Bench2Drive, GPT-6.3 Astra retains 147 of SimLingo's 150 successes and adds 55 (\cref{fig:anatomy}b). The two systems share control at least once while moving on 145 of the 147 retained routes and 54 of the 55 newly successful ones.

At the decision level, \emph{the higher-scoring agent delegates full control more often} (\cref{fig:delegation}). With SimLingo, the camera setup, and the time budget fixed, switching from GPT-6.2 Astra to GPT-6.3 Astra raises route success from 79.09\% to \textbf{91.82\%}. While the vehicle is moving, GPT-6.3 Astra leaves both steering and speed to SimLingo in 24.6\% of decisions, up from 12.6\% with GPT-6.2 Astra. On HUGSIM \citep{hugsim}, we observe a similar increase in full delegation to DrivoR \citep{drivor} while the takeover rate remains nearly constant. Yet without partial control sharing, GPT-6.3 Astra completes five fewer routes on our 44-route Bench2Drive subset (\cref{tab:ablation}). These findings suggest that effective collaboration depends on when to intervene and what to leave to the driving model.

In summary, we make three contributions.
\begin{itemize}
  \item We introduce \textbf{DriveSys$^2$}, which treats \emph{control allocation as a planning decision}. System~2 decides which aspects of motion to specify, which to delegate to a frozen System~1 model, and when to revisit that choice. The same formulation applies to control commands and trajectories.
  \item We close the loop between the agent's \emph{intent} and the vehicle's \emph{realized motion}. Before acting, System~2 can predict how the controller will track the agent's intended path. At subsequent reviews, it can compare the vehicle's actual motion with both the original plan and the prediction to decide whether to revise the plan or reassign control. On NAVSIM v2, we examine planning without execution feedback and uncover errors in simulated traffic.
  \item DriveSys$^2$ achieves \emph{state-of-the-art results} among non-privileged methods on both closed-loop benchmarks. On Bench2Drive, GPT-6.3 Astra raises SimLingo's route success rate by 23.64 percentage points to \textbf{91.82\%}. On HUGSIM Official~436, the same agent more than doubles DrivoR's HD-Score from~32.53~to~\textbf{67.49}.
\end{itemize}

\section{Related Work}
\label{sec:related}

\paragraph{Agentic systems in robotics.}
Robot-use agents can use feedback from an embodied task to revise a plan \citep{inner}. The resulting decisions can reach the robot through language commands issued to a low-level policy \citep{shi2025hi} or through spatial objectives that guide motion planning \citep{huang2023voxposer}. Reasoning and control often operate at different frequencies \citep{chen2025fast}. Recent systems overlap planning and execution \citep{dey2026asynchronous} or let low-level policies trigger deliberation based on execution progress \citep{dai2026mixed}. These interfaces shape how the planner and the controller share responsibility for adapting to changes in the environment.

\paragraph{End-to-end autonomous driving.}
End-to-end driving models trained jointly for perception and planning can produce complete motion proposals from sensor observations \citep{uniad,dt}. Language can enter this process through instruction conditioning and language--action alignment \citep{lmdrive,simlingo}. General-purpose agents can also make driving decisions directly, selecting discrete lateral and longitudinal actions \citep{bench2drivevl} or using perception tools to plan trajectories \citep{reins}. Together, these capabilities allow either system to propose how the vehicle should move.

\paragraph{Agents and driving models.}
Language models can support driving planners by providing reference trajectories \citep{drivevlm} or adaptively contributing features to a faster planner \citep{adadrive}. Given proposals from an existing driving policy, general-purpose agents can reassess the planner's choice among candidate trajectories \citep{gac} or select a recovery maneuver \citep{autoagent}. In DriveSys$^2$, the agent plans both the vehicle's motion and the division of control, preserving the driving policy's ability to respond to events that unfold after the plan is made.

\section{\texorpdfstring{DriveSys$^2$}{DriveSys2}}
\label{sec:drivesys2}

\begin{figure*}[!t]
  \centering
  \includegraphics[width=\linewidth]{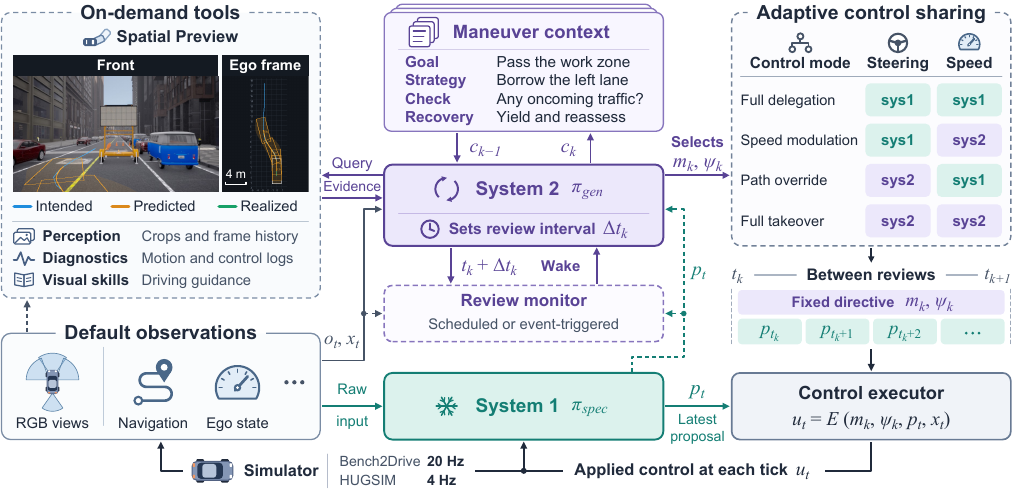}
  \caption{\textbf{Overview of DriveSys$^2$.}
  DriveSys$^2$ pairs a general-purpose agent (System~2) with a frozen driving model (System~1) in a shared control loop.
  Guided by persistent maneuver context, System~2 uses on-demand tools to inspect the scene and compare intended, predicted, and realized motion.
  It decides whether to delegate control, share control, or take over, and when to reconsider that decision.
  Between reviews, System~1 continues to update its proposals in response to new observations and the controls actually applied.}
  \label{fig:drivesys2}
\end{figure*}

DriveSys$^2$ integrates a general-purpose agent (System~2) and a frozen driving policy (System~1) in a closed-loop driving framework. We treat the allocation of control as a planning decision. System~2 decides which aspects of motion to specify, which to delegate to System~1, and when to reconsider this allocation. As illustrated in \cref{fig:drivesys2}, System~1 continues to update its proposals as new observations arrive. System~2 draws on persistent maneuver context and execution-grounded reasoning to refine its plans and adapt the division of control.

\subsection{Control Allocation as a Planning Decision}
\label{sec:formulation}

We consider closed-loop driving along a prescribed route. At each control step $t$, the driving system receives an observation $o_t$ and a measured ego state $x_t$, and issues a control command $u_t$. The frozen driving policy $\pi_{\mathit{spec}}$ (System~1) produces motion proposals in the form of control commands or trajectories. We denote its latest proposal at step $t$ by $p_t$. System~1 updates this proposal at its own frequency using new observations and feedback from the controls actually applied, even when System~2 has taken over.

The general-purpose agent $\pi_{\mathit{gen}}$ (System~2) operates at a lower, adaptive frequency, making decisions at a sequence of control steps $\{t_k\}$. At each review $t_k$, the agent receives $(o_{t_k}, x_{t_k}, p_{t_k})$ and the persistent maneuver context $c_{k-1}$. It can query read-only tools $\mathcal{T}$ for additional evidence before making the decision
\begin{equation}
  a_k = \big(m_k,\; \psi_k,\; \Delta t_k,\; c_k\big),
  \label{eq:directive}
\end{equation}
where $m_k$ selects the control mode, $\psi_k$ specifies its motion parameters, $\Delta t_k$ sets the review interval, and $c_k$ is the updated maneuver context. The review monitor schedules the next review for $t_k + \Delta t_k$ and can trigger it earlier in response to an event. Let $t_{k+1}$ denote the actual next review step. Between reviews, the control executor $E$ computes
\begin{equation}
  u_t = E\big(m_k,\psi_k,p_t,x_t\big),
  \qquad t_k \leq t < t_{k+1}.
  \label{eq:execution}
\end{equation}
The directive $(m_k,\psi_k)$ remains fixed throughout this interval, while the latest proposal $p_t$ and measured ego state $x_t$ can change at each step. For example, a speed cap set by System~2 can remain in effect while System~1 steers through a bend and brakes for traffic.

\subsection{Persistent Maneuver Context}
\label{sec:context}

Complex driving maneuvers, such as borrowing an opposing lane to bypass roadworks, yielding to an emergency vehicle, or merging into dense traffic, often span multiple agent decisions and changes in control allocation. Reasoning independently at each decision can lead to inconsistent plans, shifting spatial references, and oscillatory behavior. DriveSys$^2$ preserves continuity across decisions through a lightweight maneuver state, pose-anchored path tracking, and a bounded multi-turn session.

\paragraph{Lightweight maneuver state.}
System~2 maintains a structured representation of its current goal, strategy, conditions to verify at the next review, and recovery options. These elements are updated as the maneuver unfolds, allowing the agent to adapt its immediate strategy while preserving the broader objective. For example, when bypassing roadworks, the agent may temporarily yield to oncoming traffic while retaining its intent to return to the original lane.

\paragraph{Pose-anchored path tracking.}
When System~2 specifies a reference path $\mathcal{P}_k$ in the ego frame at decision step $t_k$, the executor anchors it to the vehicle pose at that instant. Let $T_t \in \mathrm{SE}(2)$ denote the transformation from the ego frame at step $t$ to a fixed reference frame. At any subsequent step $t$, the reference path expressed in the current ego frame is
\begin{equation}
  \mathcal{P}_{k\rightarrow t} = T_t^{-1} T_{t_k} \mathcal{P}_k.
  \label{eq:anchored-path}
\end{equation}
The executor tracks progress along this fixed reference and measures lateral and heading deviations. At subsequent reviews, System~2 can continue the remaining path, revise its geometry, or delegate control back to System~1 without inadvertently shifting the original endpoint as the vehicle advances.

\paragraph{Interaction history.}
DriveSys$^2$ maintains a continuous interaction history across reviews, preserving earlier observations, reasoning, and tool evidence. When the context budget is reached, a new session inherits the maneuver state, recent decisions, measured execution feedback, and references to archived evidence. This preserves decision continuity over extended driving episodes while bounding the context required for inference.

\subsection{Execution-Grounded Planning}
\label{sec:grounding}

Planning a maneuver requires reasoning about both the surrounding environment and the vehicle's response to control commands. For example, a reference path may pass safely between construction barriers while the vehicle's rear wheels cut across a barrier during a turn. DriveSys$^2$ grounds the agent's planning in geometric evidence from the scene and the physical consequences of its actions, combining active perception, motion prediction, and execution feedback in a closed loop.

\paragraph{Active perception.}
System~2 selectively acquires additional evidence through an on-demand toolset. The agent can inspect regions of interest across camera views and revisit historical observations to resolve spatial and temporal ambiguities. Using camera calibration and measured ego motion, it can project visible ground contacts onto the road plane, estimate lane geometry, and infer the relative motion of surrounding traffic. These capabilities enable the agent to gather decision-relevant information, such as whether an approaching vehicle will reach a conflict point before the ego vehicle clears it.

\paragraph{From intent to realized motion.}
DriveSys$^2$ aligns three complementary representations of motion in a common ego-centric frame (\cref{fig:drivesys2}). The \emph{intended motion} consists of a reference path $\mathcal{P}_k$ proposed by either system and a target speed $v_j^{\mathrm{ref}}$ at each rollout step $j$. We initialize the rollout with the measured vehicle state $\hat{x}_0=x_{t_k}$ and the current controller state $\hat{h}_0=h_{t_k}$. At each step, the tracking controller $C$ computes a command $\hat{u}_j$ and updates its internal state. A calibrated vehicle dynamics model $F$ then predicts the next vehicle state:
\begin{equation}
  \begin{aligned}
    (\hat{u}_j,\hat{h}_{j+1}) &= C(\hat{x}_j,\hat{h}_j,\mathcal{P}_k,v_j^{\mathrm{ref}}), \\
    \hat{x}_{j+1} &= F(\hat{x}_j,\hat{u}_j).
  \end{aligned}
  \label{eq:motion-rollout}
\end{equation}
The resulting \emph{predicted motion} captures the vehicle's response to steering and acceleration commands, including deviations from the intended path. We project the predicted vehicle poses and swept body footprint onto calibrated camera views to support spatial reasoning about clearance. As execution proceeds, measured displacement, orientation, and tracking errors characterize the \emph{realized motion}.

Before acting, System~2 can compare intended and predicted motion to anticipate execution constraints. At subsequent reviews, discrepancies between predicted and realized motion inform plan revision and control reallocation.

\subsection{Adaptive Control Sharing}
\label{sec:collab}

DriveSys$^2$ enables System~2 to selectively delegate aspects of motion to System~1 throughout a maneuver. As formulated in \cref{eq:execution}, the executor combines the agent's directive $(m_k,\psi_k)$ with the continuously updated proposal $p_t$ from System~1. During a lane change, for instance, System~2 can specify the lateral path while System~1 continues to adjust speed in response to surrounding traffic.

\paragraph{Control allocation.}
At each review, System~2 selects a control mode $m_k$ and its associated motion parameters $\psi_k$ (\cref{fig:drivesys2}). Under \emph{full delegation}, System~1 retains control over both steering and speed. Under \emph{full takeover}, System~2 specifies both independently. \emph{Partial control sharing} enables finer-grained collaboration through two complementary forms of intervention:

\begin{itemize}
  \item \emph{Speed modulation.} System~2 adjusts the speed profile while retaining the path proposed by System~1. A speed constraint can remain active across successive policy updates, allowing System~1 to adapt its steering and brake more strongly when necessary.
  \item \emph{Path override.} System~2 supplies an alternative reference path while delegating longitudinal control to System~1, preserving its learned acceleration and braking responses along the new path.
\end{itemize}

\paragraph{Reactive reassessment.}
System~2 schedules its next review through the interval $\Delta t_k$, adapting the frequency of deliberation to the anticipated demands of the maneuver. Between reviews, a lightweight monitor tracks changes in System~1's proposals, measured vehicle motion, and navigation instructions. Events such as sudden braking, unexpected deceleration, or prolonged lack of progress can trigger an earlier review. System~2 can then reassess the current division of control without necessarily changing it.

\begin{table*}[t]
  \newcommand{\bTwoDelta}[1]{\hspace{0.4em}{\footnotesize
    \ifdim#1pt<0pt\relax\color{b2dRed}\else\color{b2dTeal}\fi$#1$}}
  \caption{
    \textbf{Closed-loop driving performance on Bench2Drive.} Teal and red indicate gains and losses, respectively, in Driving Score (DS) and Success Rate (SR, in percentage points) relative to the corresponding System~1 model alone. We compute changes before rounding. \textbf{Bold} and \underline{underlining} indicate the best and second-best non-privileged results, respectively.
  }
  \label{tab:b2d-main}
  \begin{center}
    \begin{small}
      \setlength{\tabcolsep}{2pt}
      \renewcommand{\arraystretch}{1.06}
      \begin{tabular*}{0.90\linewidth}{@{\extracolsep{\fill}} l c c l l @{}}
        \toprule
        \textbf{Method} & \textbf{Cameras} & \textbf{Additional inputs} & \textbf{DS $\uparrow$} & \textbf{SR (\%) $\uparrow$} \\
        \midrule
        DriveTransformer \citep{dt} & 6 & -- & 62.90 & 36.36 \\
        DriveMoE \citep{yang2026drivemoe} & 6 & -- & 74.22 & 48.64 \\
        SimLingo \citep{simlingo} & 1 & -- & 85.71 & 68.18 \\
        REINS (GPT-6.2 Sol) \citep{reins} & 8 & TFv6 BEV & 87.10 & 69.55 \\
        REINS (Gemini 4 Neon) & 8 & TFv6 BEV & 94.52 & 83.18 \\
        TFv6 \citep{nguyen2026lead} & 3 & LiDAR + Radar & 95.20 & 86.80 \\
        BridgeDrive \citep{bridgedrive} & 3 & LiDAR + Radar & \underline{96.34} & \underline{89.25} \\
        \addlinespace[2pt]
        PDM-Lite \citep{pdmlite} & -- & Ground truth & 96.66 & 91.82 \\
        LEAD \citep{nguyen2026lead} & -- & Ground truth & 96.80 & 96.60 \\
        \midrule
        \multicolumn{5}{@{}l}{\textbf{DriveSys$^2$} (sys1 + sys2)} \\
        DriveTransformer + Qwen4-35B-A3B & 6 & -- & 66.83\bTwoDelta{+3.92} & 34.55\bTwoDelta{-1.82} \\
        DriveTransformer + GPT-6.2 Astra & 6 & -- & 90.18\bTwoDelta{+27.28} & 76.36\bTwoDelta{+40.00} \\
        SimLingo + Qwen4-35B-A3B & 5 & -- & 73.95\bTwoDelta{-11.76} & 48.64\bTwoDelta{-19.55} \\
        SimLingo + GPT-6.2 Astra & 5 & -- & 92.06\bTwoDelta{+6.35} & 79.09\bTwoDelta{+10.91} \\
        SimLingo + GPT-6.2 Sol & 5 & -- & 92.12\bTwoDelta{+6.41} & 79.09\bTwoDelta{+10.91} \\
        SimLingo + GPT-6.3 Astra & 5 & -- & \textbf{96.96}\bTwoDelta{+11.25} & \textbf{91.82}\bTwoDelta{+23.64} \\
        \bottomrule
      \end{tabular*}
    \end{small}
  \end{center}
  \vskip -0.15in
\end{table*}

\section{Experiments}
\label{sec:exp}

We developed DriveSys$^2$ on 12 Bench2Drive-style training routes with SimLingo as System~1 and GPT-6.2 Astra as System~2 (GPT-6 Astra during early development). The core design remains unchanged across benchmarks, with minor adaptations to platform-specific interfaces and evaluation protocols (Appendix~\ref{app:platform-adapt}). All code, configurations, and skills are frozen before evaluation.

Our evaluation spans four System~2 agents and four frozen System~1 driving models. Bench2Drive \citep{bench} serves as our primary closed-loop benchmark, while HUGSIM \citep{hugsim} evaluates cross-platform transfer. Both simulators pause during agent inference. We further examine one-shot planning on the navhard split of NAVSIM v2 \citep{navsim}, where the agent must commit to a four-second trajectory without execution feedback. Appendix~\ref{app:experimental-details} provides further experimental details.

\subsection{Closed-Loop Driving Performance}
\label{sec:exp-main}

\begin{figure*}[!t]
  \centering
  \includegraphics[width=\linewidth]{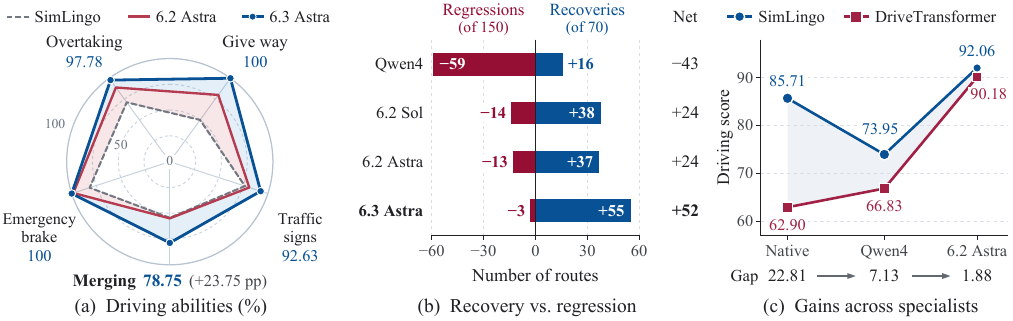}
  \caption{\textbf{Driving abilities, paired route outcomes, and transfer across driving models on Bench2Drive.}
  (a) Five-ability scores with frozen SimLingo; Merging rises from 55.00\% with GPT-6.2 Astra to 78.75\% with GPT-6.3 Astra.
  (b) Route-level recoveries (of 70 native failures) versus regressions (of 150 native successes) relative to SimLingo.
  (c) Pairing with GPT-6.2 Astra lifts DriveTransformer by 27.28 DS points and SimLingo by 6.35, narrowing the gap between them from 22.81 to 1.88.}
  \label{fig:anatomy}
\end{figure*}

\paragraph{Bench2Drive.}
With GPT-6.3 Astra and frozen SimLingo, DriveSys$^2$ sets a new state of the art among non-privileged methods on Bench2Drive, achieving a Driving Score of 96.96 and a success rate of 91.82\% (\cref{tab:b2d-main}). Using camera-only perception, it matches the success rate of the privileged PDM-Lite planner. The pair retains 147 of SimLingo's 150 successes and completes 55 of the remaining 70 routes (\cref{fig:anatomy}b).

\paragraph{Scaling the general-purpose agent.}
We vary only the System~2 agent paired with frozen SimLingo. Route success rises from 48.64\% with Qwen4-35B-A3B to 79.09\% with GPT-6.2 Astra and 91.82\% with GPT-6.3 Astra. The Astra pairings differ in outcome on 34 routes, 31 of which favor GPT-6.3 (\cref{tab:paired}). Ten of these 31 restore successes that GPT-6.2 lost relative to SimLingo. On the other 21, both SimLingo alone and its pairing with GPT-6.2 failed. Upgrading the agent thus preserves more of the driving model's existing successes while extending the range of situations the pair can handle.

\begin{table}[t]
  \caption{\textbf{HUGSIM results.} We evaluate each frozen System~1 model alone (\emph{native}) and paired with a System~2 agent ($+$) in DriveSys$^2$. RC denotes route completion. Col.\ counts scenarios with a collision.}
  \label{tab:hugsim}
  \centering
  \footnotesize
  \setlength{\tabcolsep}{1.5pt}
  \begin{tabular*}{0.94\columnwidth}{@{\extracolsep{\fill}}lrrr@{}}
    \toprule
    \textbf{Method} & \textbf{HD-Score $\uparrow$} & \textbf{RC (\%) $\uparrow$} & \textbf{Col. $\downarrow$} \\
    \midrule
    \multicolumn{4}{@{}l}{\textit{Pre-challenge 345}} \\
    DrivoR (native) & 32.67 & 47.16 & 216 (62.6\%) \\
    \quad + GPT-6.2 Astra & 63.05 & 70.18 & 120 (34.8\%) \\
    \quad + GPT-6.3 Astra & \textbf{65.32} & \textbf{74.83} & \textbf{98 (28.4\%)} \\
    \cmidrule{1-4}
    ZTRS (native) & 34.62 & 47.77 & 201 (58.3\%) \\
    \quad + GPT-6.2 Astra & 59.61 & 67.59 & 120 (34.8\%) \\
    \quad + GPT-6.3 Astra & 61.08 & 71.12 & 114 (33.0\%) \\
    \midrule
    \multicolumn{4}{@{}l}{\textit{Official 436}} \\
    DrivoR (native) & 32.53 & 44.93 & 273 (62.6\%) \\
    \quad + GPT-6.3 Astra & \textbf{67.49} & \textbf{75.78} & \textbf{113 (25.9\%)} \\
    \cmidrule{1-4}
    ZTRS (native) & 35.47 & 46.55 & 253 (58.0\%) \\
    \quad + GPT-6.3 Astra & 66.22 & 74.13 & 126 (28.9\%) \\
    \bottomrule
  \end{tabular*}
\end{table}

\paragraph{HUGSIM.}
As shown in \cref{tab:hugsim}, DriveSys$^2$ with GPT-6.3 Astra and DrivoR achieves a state-of-the-art HD-Score of 67.49 on Official 436. Across both DrivoR and ZTRS \citep{ztrs}, GPT-6.3 Astra improves HD-Score by over 30 points and at least halves the number of scenarios with collisions. On Pre-challenge 345, GPT-6.3 Astra outperforms GPT-6.2 Astra with either model. These results demonstrate that DriveSys$^2$ generalizes across driving models and simulation platforms with only minor implementation changes.

\subsection{When and Where Control Sharing Helps}
\label{sec:exp-anatomy}

\paragraph{Across model pairings.}
The same agent can help one driving model and hinder another. Qwen4-35B-A3B raises DriveTransformer's DS by 3.92 points but lowers SimLingo's by 11.76 (\cref{tab:b2d-main}). With SimLingo, it recovers 16 failures at the cost of 59 previously successful routes (\cref{fig:anatomy}b). GPT-6.2 Astra improves both models, narrowing their 22.81-point gap in native DS to 1.88 points (\cref{fig:anatomy}c). On the 57 routes where neither native model records a success, Astra succeeds on 36 with DriveTransformer and 30 with SimLingo. A stronger driving model still produces the better pair, but a driving model does not need strong standalone decision-making to be a useful System~1 partner once System~2 handles the harder interactions.

\paragraph{Across driving abilities.}
The breakdown by ability in \cref{fig:anatomy}a reveals where each agent helps SimLingo. Pairing SimLingo with GPT-6.2 Astra substantially improves emergency braking, yielding, and overtaking, while leaving merging performance nearly unchanged. With GPT-6.3 Astra, the benefits extend to the Merging category, where the route success rate rises from 54.43\% for native SimLingo to 78.75\% for the pair (\cref{tab:b2d-ability}). Merging alone accounts for 19 of the 28 net additional successes between Astra generations. These results suggest that within DriveSys$^2$, a more capable general-purpose agent can help the same driving model handle a wider range of maneuvers.

\begin{figure}[t]
  \centering
  \includegraphics[width=\columnwidth]{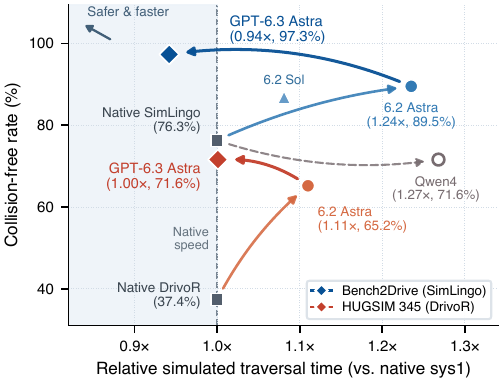}
  \caption{\textbf{Safety versus simulated traversal time across benchmarks.} On both benchmarks, DriveSys$^2$ with GPT-6.2 Astra as System~2 improves the collision-free rate over System~1 alone but takes longer. With GPT-6.3 Astra, the rate rises further while mean simulated traversal time falls to $0.94\times$ that of SimLingo on Bench2Drive and $1.00\times$ that of DrivoR on HUGSIM Pre-challenge 345. We measure collision-free rates over all scored episodes. Each traversal time ratio compares a pairing with its native driving model on their shared successes (Bench2Drive) or shared collision-free completions (HUGSIM).}
  \label{fig:scaling}
\end{figure}

\paragraph{Collision avoidance and traversal time.}
Do the agents avoid collisions by driving more slowly? \Cref{fig:scaling} compares the traversal time of each pairing with that of its native driving model on shared successful episodes. On Bench2Drive, the collision-free rate rises from 76.3\% for SimLingo to 89.5\% with GPT-6.2 Astra and 97.3\% with GPT-6.3 Astra. For a direct comparison across agent generations, we further examine the 137 routes completed successfully by all three systems. GPT-6.2 Astra increases mean traversal time from 28.38\,s to 35.06\,s, while GPT-6.3 Astra brings it back to 28.41\,s. The same pattern holds on the 84 shared collision-free completions in HUGSIM Pre-challenge 345 (23.02, 25.55, and 23.04\,s, respectively).
Across both benchmarks, GPT-6.3 Astra improves collision avoidance without the additional traversal time observed with GPT-6.2 Astra.

\subsection{How Agents Share Control}
\label{sec:exp-sharing}

\begin{figure}[t]
  \centering
  \includegraphics[width=0.76\linewidth]{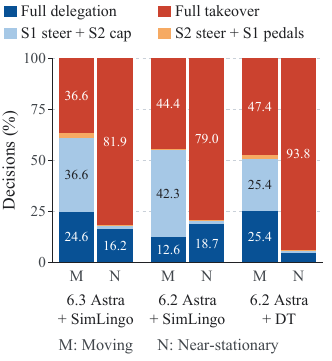}
  \caption{\textbf{Control allocation on Bench2Drive.} Bars show decision shares while moving ($|v|\geq 0.1$~m/s) and near standstill ($|v|<0.1$~m/s). S1 denotes the driving model, S2 denotes Astra, and DT denotes DriveTransformer. Segments below 5\% are unlabeled.}
  \label{fig:mechanism}
\end{figure}

\begin{figure*}[!t]
  \centering
  \includegraphics[width=\textwidth]{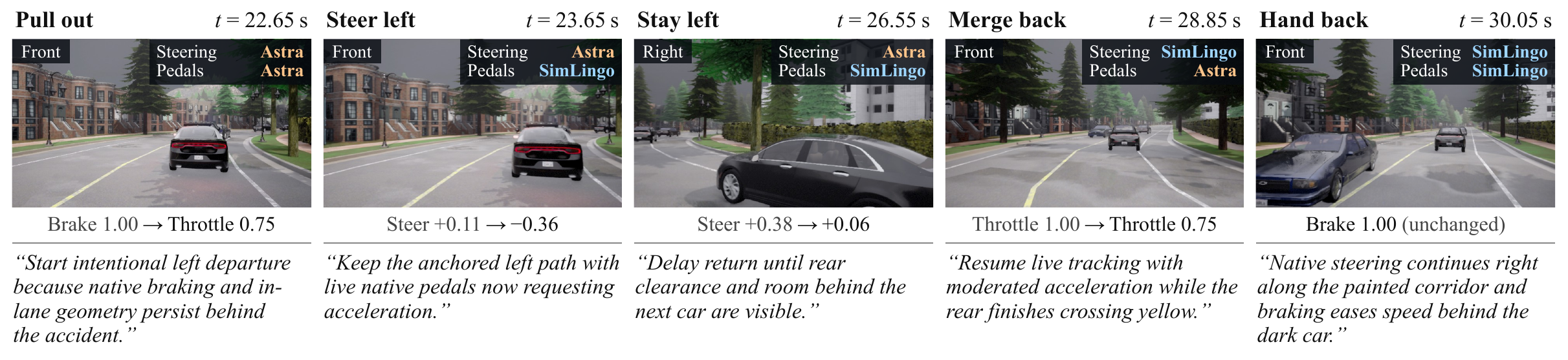}
  \caption{\textbf{Sharing control to bypass a blocked lane.} Bench2Drive route~25857, with a driving score of 54.19 for SimLingo alone and 100.00 for DriveSys$^2$ with GPT-6.3 Astra. At 23.65\,s, Astra corrects SimLingo's steering direction while retaining its pedal commands. At 28.85\,s, SimLingo steers while Astra limits speed to 6.8\,m/s, reducing throttle from 1.00 to 0.75. By 30.05\,s, SimLingo again controls both steering and speed. Arrows run from SimLingo's proposal to the command executed in the same frame. Italics quote Astra's decision log.}
  \label{fig:route-bypass}
\end{figure*}

\begin{figure}[t]
  \centering
  \includegraphics[width=\columnwidth]{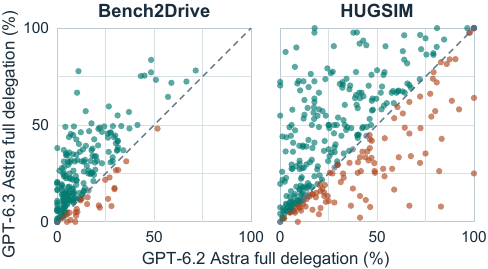}
  \caption{\textbf{Full delegation by episode.} Each point pairs two runs of the same episode. Both axes report the percentage of moving decisions ($|v|\geq 0.1$~m/s) that leave both steering and speed to the driving model. GPT-6.3 Astra delegates more often (above the diagonal) on 182 of 220 Bench2Drive routes with SimLingo and 224 of 345 HUGSIM scenarios with DrivoR.}
  \label{fig:delegation}
\end{figure}

\paragraph{Control allocation within a drive.}
Both Astra versions routinely switch among full delegation, partial control sharing, and full takeover. While moving, GPT-6.2 and GPT-6.3 Astra use all three modes on 192 and 193 of 220 Bench2Drive routes, respectively, and on 231 and 232 of 345 HUGSIM scenarios (\cref{tab:modes}). The allocation of control varies with vehicle motion (\cref{fig:mechanism}), with GPT-6.3 Astra taking full control in 81.9\% of decisions near standstill compared with 36.6\% while moving on Bench2Drive. \Cref{fig:route-bypass} illustrates how control is shared during a single maneuver. On route~25857, GPT-6.3 Astra steers around an obstruction while retaining SimLingo's pedal commands. As the vehicle returns to its lane, Astra hands steering back to SimLingo while limiting speed, then restores full delegation.

\paragraph{Stronger agents delegate more often.}
Despite achieving higher driving scores on both benchmarks, GPT-6.3 Astra delegates full control to the driving model more frequently than GPT-6.2 Astra (\cref{fig:delegation}). With SimLingo, full delegation nearly doubles from 12.6\% to 24.6\% of moving decisions, accompanied by fewer full takeovers. With DrivoR, it rises from 30.8\% to 40.9\%, primarily at the expense of partial control sharing. This pattern persists when accounting for decision frequency and vehicle speed (\cref{tab:exposure}). These results suggest that more capable agents can make more effective use of existing driving models by better recognizing when to leave their decisions intact.

\subsection{Ablation Studies}
\label{sec:exp-ablation}

\begin{table}[t]
  \caption{
    \textbf{Component ablations on Bench2Drive.} Col.\ counts routes with collisions and Dec.\ reports mean agent decisions per route. Appendix~\ref{app:ablation} details the protocol and route-level results.
  }
  \label{tab:ablation}
  \begin{center}
    \begin{scriptsize}
      \setlength{\tabcolsep}{1.5pt}
      \begin{tabular*}{\columnwidth}{@{\extracolsep{\fill}} l c c c c c @{}}
        \toprule
        \textbf{Method} & \textbf{DS $\uparrow$} & \textbf{RC $\uparrow$} & \textbf{SR $\uparrow$} & \textbf{Col. $\downarrow$} & \textbf{Dec.} \\
        \midrule
        Native SimLingo (1 Cam) & 88.63 & 98.66 & 72.73 & 9 & -- \\
        DriveSys$^2$ (5 Cam) & 96.19 & 98.58 & \textbf{90.91} & \textbf{2} & 108.8 \\
        Agent alone (4 Cam) & 90.43 & 93.93 & 77.27 & 3 & 130.3 \\
        w/o Partial Sharing & 92.30 & 97.60 & 79.55 & 5 & 106.4 \\
        w/o Motion Grounding & 92.22 & 97.18 & 79.55 & 5 & 124.8 \\
        w/o Active Perception & 92.35 & \textbf{98.93} & 81.82 & 7 & 119.9 \\
        w/o Reactive Reassessment & 95.47 & 97.29 & 88.64 & \textbf{2} & 114.1 \\
        w/o Experience-Based Skills & \textbf{96.59} & 98.55 & 88.64 & \textbf{2} & 122.3 \\
        \bottomrule
      \end{tabular*}
    \end{scriptsize}
  \end{center}
  \vskip -0.15in
\end{table}

\begin{table}[!t]
  \caption{\textbf{Effect of motion grounding on control allocation.} Moving decisions (\%) on the 35 Bench2Drive routes both variants complete successfully.}
  \label{tab:motion-grounding}
  \centering
  \scriptsize
  \setlength{\tabcolsep}{2pt}
  \begin{tabular*}{\columnwidth}{@{\extracolsep{\fill}}lccc@{}}
    \toprule
    \textbf{Variant} & \textbf{Full delegation} & \textbf{Partial sharing} & \textbf{Full takeover} \\
    \midrule
    DriveSys$^2$ & 24.3 & 38.6 & 37.2 \\
    w/o Motion Grounding & 18.3 & 38.8 & 42.9 \\
    \midrule
    $\Delta$ (pp) & \textcolor{b2dRed}{$-6.0$} & \textcolor{b2dTeal}{$+0.3$} & \textcolor{b2dTeal}{$+5.7$} \\
    \bottomrule
  \end{tabular*}
\end{table}

We evaluate all variants on the same 44 Bench2Drive routes, randomly sampling one per scenario type (\cref{tab:ablation}). With GPT-6.3 Astra as System~2 and SimLingo as System~1, we ablate one component of DriveSys$^2$ at a time.

\paragraph{Fine-grained control sharing.}
Given that the stronger agent delegates full control more frequently, could it achieve comparable performance simply by choosing when to delegate and when to take over? GPT-6.3 Astra alone achieves a success rate of 77.27\%, already exceeding SimLingo's 72.73\%. Allowing Astra to switch between full delegation and full takeover yields a modest improvement to 79.55\%. When Astra can allocate steering and speed independently, the success rate rises to 90.91\%. The full system retains all 35 successes of binary switching and completes five additional routes, all involving junctions or crossings. Under binary switching, three of these routes end in collisions and two remain incomplete (Appendix~\ref{app:ablation}). Much of the benefit of collaboration thus comes from the flexibility to combine the two policies within a single decision.

\paragraph{Motion grounding.}
Without motion previews and explicit execution feedback, Astra takes full control more frequently (\cref{tab:motion-grounding}), yet its driving score falls by 3.97 points. This shift occurs despite an unchanged driving model, control interface, and action space. These findings suggest that effective delegation itself requires reasoning about the physical consequences of the driving model's proposals. By predicting how the vehicle will respond to a proposed action and comparing its predictions with the vehicle's actual motion during execution, the agent can better judge when to continue delegating and when to intervene.

\paragraph{Active perception supports safer driving.}
Without on-demand visual inspection and geometric measurement, DriveSys$^2$ achieves the highest route completion among all variants (98.93\%), yet the number of routes with collisions rises from two to seven, the largest increase across all component ablations. The ablated agent fails on five of the 40 routes that the full system completes successfully, with a collision in every case. The resulting drop in DS is comparable to that of removing partial control sharing (3.84 vs.\ 3.89 points). These results suggest that active perception helps the agent resolve spatial and temporal uncertainties before committing to a maneuver.

\paragraph{Reactive reassessment and experience-based skills.}
Removing either component reduces GPT-6.3 Astra's success rate by 2.27 percentage points, from 40 to 39 successful routes out of 44. Without early wakeups, Astra makes 114.1 decisions per route on average, compared with 108.8 in the full system. These results suggest that GPT-6.3 Astra already schedules its reviews effectively, with early wakeups providing a lightweight safeguard when conditions change between scheduled reviews.

Removing the six experience-based skill cards increases the average number of decisions per route from 108.8 to 122.3 for GPT-6.3 Astra. Its DS rises slightly from 96.19 to 96.59, and the number of routes with collisions remains at two. For GPT-6.2 Astra, removing the same cards lowers DS by 2.71 points and increases the number of routes with collisions from one to five (\cref{tab:ablation-full}). The cards thus appear to improve safety primarily for the weaker agent and account for little of GPT-6.3 Astra's gains over SimLingo.

\subsection{One-Shot Planning on NAVSIM}
\label{sec:exp-navsim}

\begin{table}[t]
  \caption{\textbf{Performance on the navhard split of NAVSIM v2.} DriveSys$^2$ pairs GPT-6.3 Astra with DrivoR. Stage~1 comprises 450 real observations and Stage~2 comprises 5,462 synthetic observations. We follow the official aggregation protocol for each stage.}
  \label{tab:navsim}
  \centering
  \small
  \setlength{\tabcolsep}{0pt}
  \newcommand{\navHeader}[1]{\makebox[0.2\columnwidth][c]{#1}}
  \begin{tabular}{@{}lcccc@{}}
      \toprule
      & \multicolumn{2}{c}{\textbf{Stage 1 (Real)}} & \multicolumn{2}{c}{\textbf{Stage 2 (Synthetic)}} \\
      \cmidrule(lr){2-3}\cmidrule(lr){4-5}
      \makebox[0.2\columnwidth][l]{\textbf{Metric} $\uparrow$} & \navHeader{DrivoR} & \navHeader{DriveSys$^2$} & \navHeader{DrivoR} & \navHeader{DriveSys$^2$} \\
      \midrule
      NC & \textbf{99.11} & 98.44 & 92.28 & \textbf{95.67} \\
      DAC & \textbf{98.22} & 94.44 & 91.59 & \textbf{93.43} \\
      DDC & \textbf{99.33} & 98.56 & \textbf{97.29} & 96.52 \\
      TLC & 99.78 & \textbf{100.00} & 99.08 & \textbf{99.09} \\
      \midrule
      EP & \textbf{75.42} & 75.23 & 75.71 & \textbf{77.87} \\
      TTC & \textbf{98.67} & 98.44 & 90.59 & \textbf{92.22} \\
      LK & \textbf{94.89} & 92.22 & 56.08 & \textbf{60.36} \\
      HC & 97.56 & 97.56 & \textbf{98.41} & 94.06 \\
      EC & \textbf{70.22} & 53.78 & \textbf{44.72} & 37.31 \\
      \midrule
      \textbf{EPDMS} & \textbf{84.22} & 78.53 & 64.65 & \textbf{66.97} \\
      \midrule
      \multicolumn{5}{@{}l@{}}{\makebox[\columnwidth][l]{\textbf{Combined EPDMS}\hfill DrivoR \textbf{54.57}\hfill DriveSys$^2$ 52.94}} \\
      \bottomrule
  \end{tabular}
\end{table}

DrivoR proposes four seconds of motion on both HUGSIM and NAVSIM. On HUGSIM, DriveSys$^2$ maintains maneuver context across decisions and revises its plans as execution feedback becomes available. On NAVSIM v2, the agent plans independently for each observation and commits to the entire four-second horizon. This setting allows us to examine how the framework performs without execution feedback.
\paragraph{Performance across evaluation stages.}
The effect of collaboration differs substantially between the two stages (\cref{tab:navsim}). On real observations, pairing GPT-6.3 Astra with DrivoR reduces EPDMS by 5.70 points. On synthetic observations, the same pairing improves EPDMS by 2.32 points, with gains in collision avoidance, drivable area compliance, ego progress, time to collision, and lane keeping. These improvements suggest that the agent can compensate for weaknesses of the driving model under perturbed conditions, although the Combined EPDMS remains below that of native DrivoR (52.94 vs.\ 54.57).
\paragraph{When do plans fail?}
Departures from the drivable area account for 18 of the 23 Stage~1 cases where a nonzero score for DrivoR falls to zero with DriveSys$^2$. Among these 18 cases, the vehicle remains fully within bounds for the first two seconds in 16 and for the first three seconds in 10. These late departures highlight the opportunity for closed-loop correction, as intermediate observations allow the agent to detect emerging deviations and revise its plan before they develop into driving violations.

\paragraph{A defect in background traffic simulation.}
In the official devkit for NAVSIM v2, the traffic simulator queries a traffic-light field absent from the metric cache. Consequently, the Intelligent Driver Model (IDM) manager skips path extension, which can cause background vehicles to freeze at the ends of lane segments despite retaining a positive internal speed. When evaluating DrivoR, at least one background vehicle freezes in 216 of 450 Stage~1 inputs (48.0\%). In 49 (10.9\%), a frozen vehicle leads the ego vehicle or comes within 2\,m of it. Appendix~\ref{app:navsim-audit} details the underlying mechanism and its impact on evaluation.

\section{Discussion}
\label{sec:discussion}

\paragraph{Interpreting control allocation.}
The stronger agent delegates full control more frequently, yet restricting it to full delegation and full takeover substantially reduces driving performance. These findings suggest that effective collaboration depends on the ability to determine both \emph{when and to what extent} to rely on the driving model. By selectively retaining its learned responses while revising other aspects of motion, the agent can combine its own strategies with the driving model's capabilities in ways that neither policy could achieve independently. This flexibility underlies the multiplicative potential captured by the square in DriveSys$^2$.

Quantifying this relationship remains an open challenge. Route-level scores reveal how well two systems perform together, but provide limited insight into the value of individual control decisions. Even on identical routes, different policies encounter different traffic states as their decisions accumulate. The observed patterns of control allocation may also depend on how DriveSys$^2$ structures the agent's observations, control options, and decision intervals.

\paragraph{Toward real-time agentic driving.}
We pause the simulator during inference to isolate decision quality from inference latency. This setting already supports the offline development of autonomous driving systems for challenging scenarios, where agents can revisit collisions and deadlocks in simulation and explore alternative maneuvers. Recent advances in streaming multimodal inference suggest a path toward real-time interaction. In computer use, Skydive \citep{skydive} enables continuous video processing and rapid responses to environmental changes during action execution. Future work could integrate low-latency streaming inference into DriveSys$^2$ to enable real-time plan revision without interrupting vehicle control. Combining these capabilities could bring general-purpose agents closer to real-time driving and improve the generalization of autonomous driving systems to challenging long-tail scenarios.

\section{Conclusion}
\label{sec:conclusion}

We introduced DriveSys$^2$, a framework that treats control allocation between a general-purpose agent and a trained driving model as a planning decision. Through persistent maneuver context, active perception, and motion preview, the agent grounds its decisions in scene evidence and execution feedback. DriveSys$^2$ achieves state-of-the-art performance among non-privileged methods on both Bench2Drive and HUGSIM, demonstrating its generalization across driving models and diverse traffic scenarios. Our results highlight the potential of agentic driving to combine advances in general-purpose reasoning with specialized driving expertise at inference time.

\section*{AI Use Statement}

We used LLMs as decision-making agents in our driving experiments. We also used generative AI tools to assist with the implementation of DriveSys$^2$, analyze driving rollouts and execution logs during development, prepare figures, and refine the manuscript.

\bibliography{references}
\bibliographystyle{icml2027}

\newpage
\appendix
\onecolumn

\section{Implementation Details}
\label{app:impl}

\subsection{Agent Runtime and Tools}
\label{app:runtime}

\paragraph{Closed-loop execution.}
Algorithm~\ref{alg:drivesys2} summarizes the implementation on Bench2Drive. Appendix~\ref{app:platform-adapt} describes the adaptations to HUGSIM and NAVSIM. At each control step (20~Hz), the runtime records the current observation, updates the estimated ego pose, and retrieves the latest System~1 proposal. SimLingo updates its proposal at every step. DriveTransformer predicts at 10~Hz, and the runtime reprojects its latest path into the current ego frame on intervening steps.

System~1 controls the vehicle during the first 2\,s of initialization. At each review, the simulator pauses while System~2 examines the current scene, the latest System~1 proposal, and the maneuver context. The agent can query additional evidence before committing a decision. Between reviews, the division of control remains fixed, while the executor computes a new command at every step. System~1 continues to receive new observations and feedback on the controls actually applied, including during full takeover.

\noindent\hfill
\begin{minipage}{0.78\linewidth}
\begin{algorithm}[H]
  \caption{DriveSys$^2$ closed-loop execution}
  \label{alg:drivesys2}
  \begin{algorithmic}[1]
    \STATE \textbf{Input}\quad System~1 policy $\pi_{\mathit{spec}}$, System~2 agent $\pi_{\mathit{gen}}$, executor $E$, and tools $\mathcal{T}$
    \STATE Initialize $k \gets 0$, context $c_0$, history $\mathcal{H} \gets \emptyset$, and first review step $t_{\mathrm{due}} \gets 40$
    \STATE Set $(m_0,\psi_0)$ to full delegation
    \FOR{each control step $t = 0,1,\ldots$}
      \STATE Append $(o_t,x_t)$ to $\mathcal{H}$ and update local path progress using measured ego motion
      \STATE Obtain the latest proposal $p_t$ from $\pi_{\mathit{spec}}$ at its native update rate
      \IF{$t \geq t_{\mathrm{due}}$ or the monitor triggers an early review}
        \STATE Pause the simulator and start a new session if needed
        \STATE $k \gets k+1$
        \STATE Provide $\pi_{\mathit{gen}}$ with $(o_t,x_t,p_t,c_{k-1})$ and execution feedback since the last review
        \STATE Allow $\pi_{\mathit{gen}}$ to query $\mathcal{T}$ using evidence available through step $t$
        \STATE Commit the agent's decision $a_k=(m_k,\psi_k,\Delta t_k,c_k)$
        \STATE Schedule the next review at $t_{\mathrm{due}} \gets t + \max(2,\Delta t_k)$ and resume the simulator
      \ENDIF
      \STATE Compute $u_t \gets E(m_k,\psi_k,p_t,x_t)$
      \STATE Apply $u_t$ and report the executed command to $\pi_{\mathit{spec}}$
    \ENDFOR
  \end{algorithmic}
\end{algorithm}
\end{minipage}\hfill\null

\paragraph{Persistent context management.}
The agent records each maneuver in four fields, \emph{goal}, \emph{strategy}, \emph{next check}, and \emph{recovery}. It updates individual fields as the maneuver progresses and can associate unresolved questions with the frames that prompted them. At each review, the runtime summarizes the measured displacement, changes in speed and heading, applied controls, and tracking errors since the previous decision. Continuing a path preserves its original anchor and accumulated progress as described in \cref{sec:context}.

The interaction history includes earlier observations, reasoning, and tool responses. We use a soft threshold of 100{,}000 input tokens for session rotation. When the runtime starts a new session between reviews, it transfers the maneuver state, recent decisions, measured execution feedback, and references to archived evidence. The agent can retrieve earlier observations as needed.

\paragraph{Tool interfaces.}
At each review, System~2 receives the current RGB views and their inverse perspective mapping (IPM) onto a flat ground plane. The runtime also estimates local road geometry from RGB observations and measured ego motion. \Cref{tab:runtime-tools} groups the additional tools by function. The agent can use the result of one query to guide the next. Queries use only observations available through the current step. Only a committed action changes the active control directive.

On Bench2Drive, System~2 can retrieve guidance and visual examples on demand from six experience-based skill cards. Four cards cover exiting a parking space, changing lanes, accelerating through gaps in cross traffic, and recognizing emergency vehicles, while the other two illustrate how to use the opposing lane to pass roadworks or parked vehicles.

\paragraph{Motion preview.}
To preview a candidate path, the runtime copies the current controller state and simulates the vehicle's response from the measured ego state using \cref{eq:motion-rollout}. For a path proposed by System~1, the preview shows how the agent's tracking controller would follow that path at the specified speed. Future System~1 commands and the actions of other road users remain unknown. At the next review, the agent can compare the predicted motion with the measured response.

\begin{table}[H]
  \centering
  \caption{\textbf{Tools available to System~2 on Bench2Drive.}}
  \label{tab:runtime-tools}
  \small
  \setlength{\tabcolsep}{4pt}
  \renewcommand{\arraystretch}{1.08}
  \begin{tabular}{@{}l>{\raggedright\arraybackslash}p{0.245\linewidth}>{\raggedright\arraybackslash}p{\dimexpr0.59\linewidth-4\tabcolsep\relax}@{}}
    \toprule
    \textbf{Category} & \textbf{Capability} & \textbf{Functionality} \\
    \midrule
    \textbf{Active perception} & Multi-view inspection & Inspect selected image regions at their original resolution across available camera views. \\
    \addlinespace[2pt]
    & Temporal comparison & Compare observations across timestamps and cameras to examine object identity, relative motion, and changes in traffic interactions. \\
    \addlinespace[2pt]
    & Ground-plane measurement & Project selected image points onto the local ground plane and estimate metric positions and distances with uncertainty bounds. \\
    \addlinespace[2pt]
    & Road geometry estimation & Estimate visible road boundaries, heading, and curvature from calibrated RGB observations and measured ego motion. \\
    \midrule
    \textbf{Motion preview} & Maneuver construction & Construct candidate paths from connected motion segments or adapt the geometry proposed by System~1. \\
    \addlinespace[2pt]
    & Execution preview & Predict vehicle motion under the tracking controller and visualize the reference path and swept vehicle footprint on camera views. \\
    \addlinespace[2pt]
    & Candidate comparison & Compare alternative maneuvers from the same measured vehicle and controller state over a common prediction horizon. \\
    \midrule
    \textbf{Others} & Context and execution history & Maintain maneuver state and retrieve previous decisions, applied controls, measured motion, and recovery attempts. \\
    \addlinespace[2pt]
    & Experience retrieval & Retrieve relevant driving skills, maneuver guidance, and visual examples from the frozen experience library. \\
    \bottomrule
  \end{tabular}
\end{table}

\paragraph{Tool use in practice.}
DriveSys$^2$ combines evidence supplied at every review with additional information acquired on demand. We analyze 94,512 decisions by GPT-6.2 Astra and GPT-6.3 Astra, each paired with SimLingo on Bench2Drive and DrivoR on HUGSIM Pre-challenge 345. At each review, the agent receives the latest driving model proposal and visual observations, together with measured execution feedback from the preceding decision. On Bench2Drive, the default context also includes ground-plane projections and estimates of local road geometry. On HUGSIM, the agent additionally receives visualizations of predicted vehicle motion and swept footprints. Beyond this default context, GPT-6.3 Astra actively queries visual or geometric evidence on all 220 Bench2Drive routes and 339 of the 345 HUGSIM scenarios. It retrieves experience-based skills on 192 Bench2Drive routes and invokes additional candidate construction, inspection, or preview tools on 34. These observations illustrate how the agent supplements continuous execution feedback with selective investigation throughout a drive.

\paragraph{Control execution.}
On Bench2Drive, the executor translates the four control modes described in \cref{sec:collab} into steering, throttle, and brake commands. Under full delegation, it applies the latest System~1 commands. Under partial control sharing, System~2 either regulates speed while retaining System~1 steering or overrides the path while retaining System~1 longitudinal control. Under full takeover, System~2 controls both. Whenever System~2 assumes steering control, its controller initializes from the last applied steering command.

Under speed modulation, System~1 proposes throttle and brake commands $(\tau_1,b_1)$ and the speed controller proposes $(\tau_c,b_c)$ to enforce the cap. The executor combines them as follows.
\begin{equation}
  b = \max(b_1,b_c), \qquad
  \tau =
  \begin{cases}
    0 & \text{if } b>0,\\
    \min(\tau_1,\tau_c) & \text{otherwise}.
  \end{cases}
  \label{eq:runtime-cap}
\end{equation}
This rule preserves stronger braking by System~1 and allows the speed controller to brake even when System~1 requests acceleration. On route~1825, for example, the executor retained SimLingo's steering at 28.90\,s, suppressed its full-throttle command, and applied a brake command of 0.28 (Appendix~\ref{sec:route-audit}).

Under path override, the executor tracks the agent's lateral reference while applying the latest System~1 throttle and brake commands. Under full takeover, System~2 can specify a path with a speed profile or issue target speeds and yaw rates directly.

\paragraph{Review scheduling and reactive reassessment.}
The prompt recommends reviews every 0.5\,s during stable driving and every 0.1 or 0.2\,s during critical interactions, maneuver transitions, or recovery. The monitor can trigger an earlier review under the following conditions, subject to a minimum interval of two steps (0.1\,s).
\begin{itemize}
  \setlength{\itemsep}{2pt}
  \item \textbf{System~1 responses.} Braking rises above 0.5, the desired speed changes by more than 2\,m/s, or the lateral position of a near-term path waypoint changes by more than 0.65\,m between predictions.
  \item \textbf{Ego motion.} Speed changes by more than 1.5\,m/s or yaw rate by more than 0.25\,rad/s between consecutive steps. A review is also triggered after each additional 3\,s of standstill ($|v|<0.1$\,m/s).
  \item \textbf{Navigation and path progress.} The navigation command changes or the vehicle approaches the end of a path that requires continuation.
\end{itemize}
An early review advances the next decision without forcing System~2 to change the directive or reassign control.

\subsection{Platform Adaptation Details}
\label{app:platform-adapt}

We develop DriveSys$^2$ on Bench2Drive and retain its core design when transferring to HUGSIM and NAVSIM v2. The adaptations primarily concern observation processing, motion prediction, and the execution interface. \Cref{tab:platform-adapt} summarizes the components shared across platforms and those that depend on the availability of closed-loop interaction.

\begin{table}[H]
  \centering
  \caption{\textbf{Implementation of DriveSys$^2$ across benchmarks.}}
  \label{tab:platform-adapt}
  \small
  \renewcommand{\arraystretch}{1.08}
  \begin{tabular*}{\linewidth}{@{\extracolsep{\fill}}lccc@{}}
    \toprule
    \textbf{Component} & \textbf{Bench2Drive} & \textbf{HUGSIM} & \textbf{NAVSIM v2} \\
    \midrule
    Execution interface & Vehicle control & Trajectory tracking & One-shot planning \\
    Execution frequency & 20~Hz & 4~Hz & -- \\
    \midrule
    Persistent maneuver context & $\checkmark$ & $\checkmark$ & -- \\
    Active perception & $\checkmark$ & $\checkmark$ & $\checkmark$ \\
    Motion preview & $\checkmark$ & $\checkmark$ & $\checkmark$ \\
    Execution feedback & $\checkmark$ & $\checkmark$ & -- \\
    Partial control sharing & $\checkmark$ & $\checkmark$ & $\checkmark$ \\
    Reactive reassessment & $\checkmark$ & $\checkmark$ & -- \\
    Experience-based skills & $\checkmark$ & -- & -- \\
    \bottomrule
  \end{tabular*}
\end{table}

\paragraph{HUGSIM.}
We adapt control allocation to HUGSIM's trajectory interface by composing motion proposals before they reach the platform's tracking controller. At each simulation step, System~1 produces a fresh trajectory from the latest observations. System~2 can delegate execution, share control with System~1, or take over planning. For example, a speed constraint imposed by System~2 can remain active as System~1 updates its path in response to new observations. Agent-generated paths remain anchored across successive control steps, with progress estimated from measured ego motion. Motion previews use HUGSIM's native tracking controller and vehicle dynamics to predict the execution of candidate trajectories. The agent maintains its maneuver context across reviews and can reassess its decisions in response to changes in traffic, navigation, or vehicle motion.

\paragraph{NAVSIM v2.}
We adapt DriveSys$^2$ to one-shot planning by resolving control allocation within a single planning horizon. For each observation, we submit a four-second trajectory comprising eight future rear-axle poses at 0.5\,s intervals. System~2 starts a fresh session for each input, with access to the observation history, the System~1 proposal, and tools for active perception and motion preview. The agent can adopt the proposed trajectory, revise its timing, or generate an alternative after comparing candidate trajectories under the NAVSIM tracker. For agent-generated trajectories, we apply inverse tracking compensation before submission to reduce discrepancies between intended and predicted motion. Once the trajectory is submitted, the agent receives no further observations or execution feedback and cannot revise its plan during the four-second horizon.

\section{Experimental Details}
\label{app:experimental-details}

\subsection{Model Configurations and Baselines}
\label{app:model-configurations}

\paragraph{General-purpose agents.}
Qwen4 and GPT share a runtime built on the OpenAI Codex SDK and CLI, with tools exposed via MCP. We serve Qwen4-35B-A3B \citep{qwen4-35ba3b} in FP8 using vLLM \citep{kwon2023efficient} with \texttt{xhigh} reasoning effort. We access GPT-6.2 Sol and Astra \citep{openai2026gpt62} and GPT-6.3 Astra \citep{openai2026gpt63} through OpenAI's service with \texttt{medium} reasoning effort. Bench2Drive scaling experiments fix System~1, views, tools, and six skill cards. We use both Astra models on HUGSIM and GPT-6.3 Astra with DrivoR on NAVSIM (Appendix~\ref{app:navsim-audit}).

\paragraph{Agent inputs.}
Across all benchmarks, System~2 uses calibrated RGB observations, ego motion, and navigation commands. On Bench2Drive, it uses four views (front, front-left, front-right, and rear), shared with DriveTransformer or provided alongside SimLingo's front camera. On HUGSIM, it receives three forward-facing views for KITTI-360 \citep{kitti360} and Waymo \citep{waymo} and six surround views for nuScenes \citep{nuscenes} and PandaSet \citep{pandaset}, together with simulator-provided ego poses. On NAVSIM, it can inspect all eight cameras at four timestamps spaced 0.5~s apart, while DrivoR uses four cameras at the latest timestamp. DriveSys$^2$ uses no privileged scene information or future observations.

\paragraph{Baseline sources.}
We evaluate SimLingo, DriveTransformer-Large (abbreviated as DriveTransformer), and the privileged PDM-Lite planner directly on Bench2Drive. For DriveMoE, REINS, TFv6, BridgeDrive, and LEAD we use the scores reported in the works cited in \cref{tab:b2d-main}. Camera counts include all streams used by the complete system. In particular, REINS uses two agent views and six additional views for its TFv6 bird's-eye-view representation, with a 200~s route budget \citep{reins}. \Cref{tab:hug-paired,tab:hugsim-official} report published baselines for HUGSIM Pre-challenge 345 and Official 436, respectively.

\subsection{Evaluation Protocols}
\label{app:evaluation-protocols}

\paragraph{Development and evaluation.}
We develop the framework with SimLingo on 12 Bench2Drive-style training routes. None appears in the Bench2Drive evaluation set. We freeze the code, configuration, and skill cards before evaluation. We construct the 44-route ablation set by randomly sampling one evaluation route per scenario type (Appendix~\ref{app:ablation}).

\paragraph{Bench2Drive.}
We evaluate all 220 routes of Bench2Drive v0.0.3 in CARLA \citep{carla} at 20~Hz. Each DriveSys$^2$ run has a 120~s simulated time limit. The native baselines retain their own time limits. We use the official route aggregation script for Driving Score and Success Rate. Both use a denominator of 220, so a missing result contributes zero to both metrics. The simulator repeatedly crashed on route~11755 during our PDM-Lite evaluation. Native SimLingo lacks a score on route~11715, and Qwen4 with SimLingo lacks scores on routes~11715 and~11755. For paired success counts we treat these routes as unsuccessful for the affected system. The official ability evaluator skips missing records and scores junction traversal separately for Traffic Signs (\cref{tab:b2d-ability}).

\paragraph{HUGSIM.}
For Pre-challenge 345, we follow DrivoR's HUGSIM protocol \citep{drivor}, which corrects the tracker's reference headings. On Official 436, we use the default protocol of \href{https://github.com/valeoai/HUGSIM_garage/tree/52efb724abc9316d610f0d87fddef76d58590b12}{HUGSIM Garage} (revision \texttt{52efb72}). Both evaluations run at 4~Hz for up to 400 steps (100~s) per scenario. Official 436 comprises 113 KITTI-360, 88 nuScenes, 127 PandaSet, and 108 Waymo scenarios. Pre-challenge 345 comprises 79, 87, 51, and 128 scenarios from the same sources, respectively. Within each split, we compare DriveSys$^2$ and its native driving model on the same scenarios under the same protocol. We count each scenario with a collision once, regardless of the number of contacts. The official HD-Score evaluates the proposed trajectory, while realized HD-Score evaluates the motion executed by the tracker (\cref{tab:hugsim-official}).

\paragraph{NAVSIM v2.}
We evaluate the full navhard split using the official two-stage protocol implemented in the NAVSIM v2.2 devkit. For each of 450 real and 5,462 synthetic observations, the planner submits eight future rear-axle poses at 0.5~s intervals. We score the submitted poses in a separate pass. Appendix~\ref{app:navsim-audit} describes the two-stage aggregation and the traffic simulation audit.

\paragraph{Safety and traversal time.}
In \cref{fig:scaling}, we compute collision-free rates over all scored episodes. For traversal time, we compare each pairing with its native driving model on their shared successes on Bench2Drive or shared collision-free completions on HUGSIM Pre-challenge 345 (\cref{tab:paired-times}). The three-way comparisons in \cref{sec:exp-anatomy} use the intersection across the native model and both Astra pairings. This leaves 137 Bench2Drive routes and 84 HUGSIM scenarios.

\begin{table}[!ht]
  \centering
  \caption{\textbf{Pairwise comparisons in \cref{fig:scaling}.} The collision-free column gives the count for the pairing over its scored episodes. The native rates are 167/219 for SimLingo and 129/345 for DrivoR. Both mean traversal times in a row use the same shared episodes.}
  \label{tab:paired-times}
  \small
  \setlength{\tabcolsep}{3pt}
  \begin{tabular*}{\linewidth}{@{\extracolsep{\fill}}llrrrrr@{}}
    \toprule
    \textbf{Driving model} & \textbf{Agent} & \textbf{Collision-free} & \textbf{Shared} & \textbf{Native (s)} & \textbf{Paired (s)} & \textbf{Ratio} \\
    \midrule
    SimLingo & Qwen4-35B-A3B & 156/218 & 91 & 27.16 & 34.44 & 1.27 \\
    & GPT-6.2 Sol & 191/220 & 136 & 29.77 & 32.18 & 1.08 \\
    & GPT-6.2 Astra & 197/220 & 137 & 28.38 & 35.06 & 1.24 \\
    & GPT-6.3 Astra & 214/220 & 147 & 29.99 & 28.26 & 0.94 \\
    \midrule
    DrivoR & GPT-6.2 Astra & 225/345 & 84 & 23.02 & 25.55 & 1.11 \\
    & GPT-6.3 Astra & 247/345 & 89 & 23.23 & 23.26 & 1.00 \\
    \bottomrule
  \end{tabular*}
\end{table}

\subsection{Inference Cost and Latency}
\label{app:inference-cost}

\begin{table}[!ht]
  \centering
  \caption{\textbf{Inference cost on scored Bench2Drive routes.} We report mean decisions and estimated API cost per route, and mean model responses and token counts per decision. Input counts include cached tokens. Planning time sums decision latencies within each route.}
  \label{tab:inference-cost}
  \small
  \setlength{\tabcolsep}{2.5pt}
  \begin{tabular*}{\linewidth}{@{\extracolsep{\fill}}lrrrrrrrrrr@{}}
    \toprule
    & & & \multicolumn{3}{c}{Per decision} & \multicolumn{2}{c}{Latency (s)} & \multicolumn{2}{c}{Time/route (min)} & Est. cost \\
    \cmidrule(lr){4-6}\cmidrule(lr){7-8}\cmidrule(lr){9-10}\cmidrule(l){11-11}
    \textbf{Agent} & \textbf{Routes} & \textbf{Dec./route} & \textbf{Resp.} & \textbf{In (k)} & \textbf{Out} & \textbf{P50} & \textbf{P95} & \textbf{Mean} & \textbf{Median} & \textbf{USD/route} \\
    \midrule
    \multicolumn{11}{@{}l}{\emph{SimLingo}} \\
    Qwen4-35B-A3B & 218 & 194.0 & 2.93 & 186.8 & 2,060 & 25.9 & 77.1 & 108.8 & 67.0 & -- \\
    GPT-6.2 Sol & 220 & 112.2 & 2.26 & 148.8 & 264 & 18.0 & 43.6 & 40.6 & 31.9 & 4.75 \\
    GPT-6.2 Astra & 220 & 141.6 & 2.11 & 162.3 & 202 & 25.4 & 59.4 & 71.1 & 54.1 & 27.57 \\
    GPT-6.3 Astra & 220 & 111.5 & 2.34 & 121.4 & 260 & 23.1 & 39.5 & 47.5 & 35.4 & 13.17 \\
    \midrule
    \multicolumn{11}{@{}l}{\emph{DriveTransformer}} \\
    Qwen4-35B-A3B & 220 & 280.9 & 2.80 & 178.7 & 1,998 & 23.3 & 76.6 & 150.4 & 89.4 & -- \\
    GPT-6.2 Astra & 220 & 133.7 & 2.18 & 145.4 & 219 & 24.2 & 46.5 & 60.8 & 50.9 & 21.06 \\
    \bottomrule
  \end{tabular*}
\end{table}

\paragraph{Token usage.}
We count one decision each time the planner returns an action. We sum tokens across all model responses within each decision, which may involve multiple tool calls. Cached tokens account for 90.1--93.8\% of reported input tokens across the six configurations. Latency statistics cover all 213,872 decisions on scored routes, including retries. Response and token statistics exclude 652 decisions (0.30\%) with incomplete usage records, nearly all involving failed requests.

\paragraph{Estimated inference cost.}
We apply \href{https://developers.openai.com/api/docs/pricing}{OpenAI's standard API rates} (December 29, 2026) to uncached input, cached input, and output tokens in complete records. Estimates exclude simulation, driving models, and self-hosted Qwen4. Interestingly, replacing GPT-6.2 Astra with GPT-6.3 Astra while keeping SimLingo fixed raises the driving score on Bench2Drive from 92.06 to 96.96 and reduces the estimated inference cost per route by 52.3\%. This observation suggests that future advances in general-purpose models may improve both the driving performance and inference efficiency of agentic driving systems.

\paragraph{Inference latency.}
Bench2Drive and HUGSIM pause during agent inference. We measure decision latency from the start of each planner turn through action validation, including model inference, network round trips, tool execution, and any retries (\cref{tab:inference-cost}). For GPT agents, these times can vary with network conditions and the load and availability of OpenAI's inference service during each run. Per-route totals exclude simulator startup and time spent advancing the simulation. On the 137 routes completed by SimLingo and both Astra pairings, GPT-6.2 Astra averages 120.6 decisions and 62.5 minutes of planner time per route, compared with 93.4 decisions and 39.5 minutes for GPT-6.3 Astra. These end-to-end measurements do not isolate model inference speed or establish real-time performance.

\section{Additional Results and Analysis}
\label{app:additional-results}

\subsection{Bench2Drive Supplementary Results}
\label{app:b2d}

\begin{table}[ht]
  \caption{
    \textbf{Five-ability scores on Bench2Drive (\%).} The official v0.0.3 \texttt{ability\_benchmark.py} evaluator skips missing route records and separately credits junction traversal for Traffic Signs. The final column gives the unweighted mean.
  }
  \label{tab:b2d-ability}
  \centering
  \small
  \setlength{\tabcolsep}{6pt}
  \begin{tabular}{@{} l c c c c c c @{}}
    \toprule
    \textbf{System} & \textbf{Merging} & \textbf{Overtaking} & \textbf{Emerg.\ Brake} & \textbf{Give Way} & \textbf{Traffic Signs} & \textbf{Mean} \\
    \midrule
    DriveTransformer (native) & 38.75 & 37.78 & 31.67 & 20.00 & 45.26 & 34.69 \\
    Qwen4-35B-A3B + DriveTransformer & 25.00 & 37.78 & 40.00 & 30.00 & 45.26 & 35.61 \\
    GPT-6.2 Astra + DriveTransformer & 61.25 & 82.22 & 86.67 & 70.00 & 82.11 & 76.45 \\
    \midrule
    SimLingo (native) & 54.43 & 71.11 & 81.67 & 50.00 & 76.60 & 66.76 \\
    Qwen4-35B-A3B + SimLingo & 34.62 & 40.00 & 65.00 & 70.00 & 54.30 & 52.78 \\
    GPT-6.2 Sol + SimLingo & 60.00 & 88.89 & 93.33 & 60.00 & 86.32 & 77.71 \\
    GPT-6.2 Astra + SimLingo & 55.00 & 88.89 & 98.33 & 80.00 & 81.05 & 80.65 \\
    \textbf{GPT-6.3 Astra + SimLingo} & \textbf{78.75} & \textbf{97.78} & \textbf{100.00} & \textbf{100.00} & \textbf{92.63} & \textbf{93.83} \\
    \bottomrule
  \end{tabular}
\end{table}

\begin{table}[ht]
  \caption{\textbf{Paired route outcomes across Astra versions on Bench2Drive.} Rows indicate whether native SimLingo succeeded, and columns indicate which Astra pairings succeeded. The middle columns explain the net gain of 28 routes.}
  \label{tab:paired}
  \centering
  \small
  \setlength{\tabcolsep}{6pt}
  \begin{tabular}{@{}lrrrr@{}}
    \toprule
    & \multicolumn{4}{c}{Successful pairings} \\
    \cmidrule(l){2-5}
    SimLingo & Both & 6.2 only & 6.3 only & Neither \\
    \midrule
    Success & 137 & 0 & \textbf{10} & 3 \\
    No success & 34 & 3 & \textbf{21} & 12 \\
    \midrule
    Total & 171 & 3 & \textbf{31} & 15 \\
    \bottomrule
  \end{tabular}
\end{table}

\paragraph{Performance across scenario types.}
\Cref{tab:b2d-scenario} reports results for all 44 scenario types in Bench2Drive, each represented by five routes. Native SimLingo succeeds on all five routes in 13 scenario types. This number rises to 26 with GPT-6.2 Astra and 35 with GPT-6.3 Astra. The latter retains all 26 categories in which its predecessor achieves perfect success and adds nine more. Relative to native SimLingo, GPT-6.3 Astra improves the number of successful routes in 29 scenario types, matches it in 14, and falls behind in only one. The pairing succeeds on at least one route in every scenario type.

\begin{table}[H]
  \centering
  \caption{\textbf{Per-scenario results on Bench2Drive.} We report mean Driving Score (DS) and Success Rate (SR, successes out of five). Both Astra agents use the same frozen SimLingo. Missing results count as zero for both metrics.}
  \label{tab:b2d-scenario}
  \fontsize{7.25}{7.2}\selectfont
  \setlength{\tabcolsep}{4pt}
  \begin{tabular*}{0.94\linewidth}{@{\extracolsep{\fill}}lrrrrrr@{}}
    \toprule
    & \multicolumn{2}{c}{\textbf{SimLingo}} & \multicolumn{2}{c}{\textbf{+ GPT-6.2 Astra}} & \multicolumn{2}{c}{\textbf{+ GPT-6.3 Astra}} \\
    \cmidrule(lr){2-3}\cmidrule(lr){4-5}\cmidrule(l){6-7}
    \textbf{Scenario type} & DS & SR & DS & SR & DS & SR \\
    \midrule
    Accident & 84.00 & 3/5 & 100.00 & 5/5 & 100.00 & 5/5 \\
    AccidentTwoWays & 53.95 & 1/5 & 67.05 & 2/5 & 87.20 & 4/5 \\
    BlockedIntersection & 84.00 & 3/5 & 100.00 & 5/5 & 100.00 & 5/5 \\
    ConstructionObstacle & 84.00 & 3/5 & 100.00 & 5/5 & 100.00 & 5/5 \\
    ConstructionObstacleTwoWays & 88.26 & 4/5 & 86.00 & 3/5 & 100.00 & 5/5 \\
    ControlLoss & 100.00 & 5/5 & 100.00 & 5/5 & 100.00 & 5/5 \\
    CrossingBicycleFlow & 100.00 & 5/5 & 100.00 & 5/5 & 100.00 & 5/5 \\
    DynamicObjectCrossing & 100.00 & 5/5 & 100.00 & 5/5 & 100.00 & 5/5 \\
    EnterActorFlow & 52.40 & 1/5 & 37.84 & 0/5 & 71.06 & 2/5 \\
    HardBreakRoute & 100.00 & 5/5 & 100.00 & 5/5 & 100.00 & 5/5 \\
    HazardAtSideLane & 87.20 & 4/5 & 100.00 & 5/5 & 100.00 & 5/5 \\
    HazardAtSideLaneTwoWays & 100.00 & 5/5 & 100.00 & 5/5 & 100.00 & 5/5 \\
    HighwayCutIn & 100.00 & 5/5 & 100.00 & 5/5 & 100.00 & 5/5 \\
    HighwayExit & 61.14 & 0/5 & 91.53 & 0/5 & 98.47 & 1/5 \\
    InterurbanActorFlow & 94.91 & 3/5 & 100.00 & 3/5 & 100.00 & 4/5 \\
    InterurbanAdvancedActorFlow & 100.00 & 5/5 & 92.00 & 4/5 & 100.00 & 5/5 \\
    InvadingTurn & 100.00 & 5/5 & 100.00 & 5/5 & 100.00 & 5/5 \\
    MergerIntoSlowTraffic & 75.65 & 2/5 & 100.00 & 4/5 & 100.00 & 5/5 \\
    MergerIntoSlowTrafficV2 & 83.60 & 4/5 & 70.33 & 2/5 & 81.24 & 3/5 \\
    NonSignalizedJunctionLeftTurn & 84.00 & 3/5 & 44.34 & 0/5 & 75.87 & 3/5 \\
    NonSignalizedJunctionLeftTurnEnterFlow & 72.00 & 1/5 & 76.00 & 2/5 & 84.00 & 3/5 \\
    NonSignalizedJunctionRightTurn & 76.00 & 2/5 & 77.60 & 2/5 & 100.00 & 5/5 \\
    OppositeVehicleRunningRedLight & 82.46 & 3/5 & 100.00 & 5/5 & 100.00 & 5/5 \\
    OppositeVehicleTakingPriority & 84.00 & 3/5 & 92.00 & 4/5 & 100.00 & 5/5 \\
    ParkedObstacle & 75.68 & 3/5 & 100.00 & 5/5 & 100.00 & 5/5 \\
    ParkedObstacleTwoWays & 100.00 & 5/5 & 100.00 & 5/5 & 100.00 & 5/5 \\
    ParkingCrossingPedestrian & 100.00 & 5/5 & 100.00 & 5/5 & 100.00 & 5/5 \\
    ParkingCutIn & 100.00 & 5/5 & 100.00 & 5/5 & 100.00 & 5/5 \\
    ParkingExit & 94.00 & 4/5 & 100.00 & 5/5 & 100.00 & 5/5 \\
    PedestrianCrossing & 83.60 & 3/5 & 100.00 & 5/5 & 100.00 & 5/5 \\
    SequentialLaneChange & 84.00 & 3/5 & 100.00 & 5/5 & 100.00 & 5/5 \\
    SignalizedJunctionLeftTurn & 59.60 & 1/5 & 90.30 & 4/5 & 76.45 & 3/5 \\
    SignalizedJunctionLeftTurnEnterFlow & 70.96 & 2/5 & 68.00 & 1/5 & 100.00 & 5/5 \\
    SignalizedJunctionRightTurn & 76.00 & 2/5 & 76.00 & 2/5 & 92.00 & 4/5 \\
    StaticCutIn & 84.95 & 4/5 & 100.00 & 5/5 & 100.00 & 5/5 \\
    T\_Junction & 100.00 & 5/5 & 97.63 & 4/5 & 100.00 & 5/5 \\
    VanillaNonSignalizedTurn & 100.00 & 5/5 & 100.00 & 5/5 & 100.00 & 5/5 \\
    VanillaNonSignalizedTurnEncounterStopsign & 81.74 & 4/5 & 96.00 & 4/5 & 100.00 & 5/5 \\
    VanillaSignalizedTurnEncounterGreenLight & 97.56 & 4/5 & 100.00 & 5/5 & 100.00 & 5/5 \\
    VanillaSignalizedTurnEncounterRedLight & 88.00 & 3/5 & 100.00 & 5/5 & 100.00 & 5/5 \\
    VehicleOpensDoorTwoWays & 87.20 & 4/5 & 100.00 & 5/5 & 100.00 & 5/5 \\
    VehicleTurningRoute & 85.49 & 4/5 & 100.00 & 5/5 & 100.00 & 5/5 \\
    VehicleTurningRoutePedestrian & 85.00 & 4/5 & 100.00 & 5/5 & 100.00 & 5/5 \\
    YieldToEmergencyVehicle & 70.00 & 0/5 & 88.00 & 3/5 & 100.00 & 5/5 \\
    \midrule
    \textbf{Overall} & \textbf{85.71} & \textbf{150/220} & \textbf{92.06} & \textbf{174/220} & \textbf{96.96} & \textbf{202/220} \\
    \bottomrule
  \end{tabular*}
\end{table}

\paragraph{Remaining failures.}
With GPT-6.3 Astra and SimLingo, DriveSys$^2$ succeeds on 139 of the 140 routes outside the Merging category. Merging accounts for 17 of the 18 remaining failures, despite also accounting for 19 of the 28 net additional successes over GPT-6.2 Astra. Across all 18 unsuccessful routes, six involve collisions, six reach the 120\,s time limit without a collision, and six incur route deviations or lane violations. As shown in \cref{tab:paired}, native SimLingo and its pairing with GPT-6.2 Astra both fail on 12 of these routes. Of the remaining six, three are completed only by native SimLingo and three only by the GPT-6.2 pairing. Highway exits illustrate a remaining difficulty in route adherence. The GPT-6.3 pairing achieves a mean DS of 98.47 across the five HighwayExit routes, yet succeeds on only one, with two route deviations and two outside-route-lane infractions on the remaining four.

\subsection{HUGSIM Supplementary Results}
\label{app:hugsim}

\subsubsection{Pre-challenge 345 Results and Paired Collision Outcomes}
\Cref{tab:hug-paired} compares collision outcomes for each driving model alone and when paired with Astra on the same scenarios.
\begin{table}[!ht]
  \caption{\textbf{HUGSIM Pre-challenge 345.} The first three rows are from \citet[Table~2]{drivor}. For each Astra pairing, the last three columns count scenarios with a collision only for the native model, only for the pair, or for both.}
  \label{tab:hug-paired}
  \centering
  \footnotesize
  \setlength{\tabcolsep}{2pt}
  \begin{tabular*}{\linewidth}{@{\extracolsep{\fill}}lrrrccc@{}}
    \toprule
    & & & & \multicolumn{3}{c}{Collision recorded by} \\
    \cmidrule(l){5-7}
    \textbf{Method} & \textbf{HD-Score $\uparrow$} & \textbf{RC (\%) $\uparrow$} & \textbf{Collisions $\downarrow$} & Native only & Pair only & Both \\
    \midrule
    VAD \citep{vad} & 13.40 & 31.40 & -- & & & \\
    LTF \citep{transfuser} & 23.70 & 38.90 & -- & & & \\
    UniAD \citep{uniad} & 32.70 & 45.90 & -- & & & \\
    \midrule
    DrivoR (native) & 32.67 & 47.16 & 216 (62.6\%) & & & \\
    DrivoR + GPT-6.2 Astra & 63.05 & 70.18 & 120 (34.8\%) & 107 & 11 & 109 \\
    DrivoR + GPT-6.3 Astra & \textbf{65.32} & \textbf{74.83} & \textbf{98 (28.4\%)} & 123 & 5 & 93 \\
    \midrule
    ZTRS (native) & 34.62 & 47.77 & 201 (58.3\%) & & & \\
    ZTRS + GPT-6.2 Astra & 59.61 & 67.59 & 120 (34.8\%) & 87 & 6 & 114 \\
    ZTRS + GPT-6.3 Astra & 61.08 & 71.12 & 114 (33.0\%) & 95 & 8 & 106 \\
    \bottomrule
  \end{tabular*}
\end{table}

\subsubsection{Official 436 Full Results and Breakdown}
\Cref{tab:hugsim-official} reports overall performance on Official~436 and breaks down HD-Score by scenario difficulty and source dataset.
\begin{table}[!ht]
  \caption{\textbf{HUGSIM Official 436.} We evaluate DrivoR, ZTRS, and DriveSys$^2$ at 4~Hz with a 100~s limit per scenario. HD-Score evaluates the proposed trajectory and realized HD evaluates the executed trajectory. We compute $\Delta$ before rounding. Published baseline results are taken from \citet{argus}.}
  \label{tab:hugsim-official}
  \centering
  \footnotesize
  \setlength{\tabcolsep}{2.5pt}
  \begin{tabular*}{\linewidth}{@{\extracolsep{\fill}} l l c c c c @{}}
    \toprule
    \multicolumn{6}{@{}l}{\textbf{(a) Overall results}} \\
    \textbf{Method} & \textbf{Type / sys1} & \textbf{HD-Score $\uparrow$} & \textbf{Realized HD $\uparrow$} & \textbf{RC (\%) $\uparrow$} & \textbf{Collisions $\downarrow$} \\
    \midrule
    VAD \citep{vad} & End-to-end & 12.40 & 23.30 & -- & -- \\
    LTF \citep{transfuser} & End-to-end & 20.90 & 30.60 & -- & -- \\
    UniAD \citep{uniad} & End-to-end & 29.80 & 39.40 & -- & -- \\
    DrivoR \citep{drivor} (reported) & Native sys1 & 33.50 & 40.10 & -- & -- \\
    GTRS-Dense \citep{gtrs} & Trajectory scorer & 34.40 & 41.10 & -- & -- \\
    LTFv6 \citep{nguyen2026lead} & End-to-end & 34.90 & 41.30 & -- & -- \\
    ZTRS \citep{ztrs} (reported) & Native sys1 & 34.90 & 42.00 & -- & -- \\
    TOAD \citep{toad} & Test-time opt. & 36.10 & 41.80 & -- & -- \\
    ARGUS \citep{argus} & Self-play E2E & 53.60 & 57.40 & -- & -- \\
    \midrule
    ZTRS (native) & Native sys1 & 35.47 & 42.49 & 46.55 & 253 (58.0\%) \\
    DrivoR (native) & Native sys1 & 32.53 & 39.05 & 44.93 & 273 (62.6\%) \\
    DriveSys$^2$ (GPT-6.3 Astra) & ZTRS & 66.22 & 70.27 & 74.13 & 126 (28.9\%) \\
    \textbf{DriveSys$^2$ (GPT-6.3 Astra)} & \textbf{DrivoR} & \textbf{67.49} & \textbf{70.82} & \textbf{75.78} & \textbf{113 (25.9\%)} \\
    \bottomrule
  \end{tabular*}

  \vspace{4pt}

  \begin{tabular*}{\linewidth}{@{\extracolsep{\fill}} l c c c c c c c c @{}}
    \toprule
    \multicolumn{9}{@{}l}{\textbf{(b) HD-Score by difficulty and source dataset}} \\
    \textbf{Method} & \textbf{Easy} & \textbf{Medium} & \textbf{Hard} & \textbf{Extreme} & \textbf{KITTI-360} & \textbf{nuScenes} & \textbf{PandaSet} & \textbf{Waymo} \\
    \midrule
    UniAD & 59.20 & 36.50 & 18.90 & 6.70 & 6.30 & 34.30 & 38.40 & 40.40 \\
    LTFv6 & 74.40 & 44.90 & 16.90 & 5.80 & 23.20 & 42.30 & 38.80 & 36.50 \\
    ZTRS (reported) & 77.40 & 35.00 & 21.40 & 14.30 & 29.10 & 42.20 & 34.90 & 35.00 \\
    TOAD & 75.90 & 41.10 & 16.90 & 15.30 & 23.00 & 44.30 & 36.40 & 42.60 \\
    ARGUS & 85.70 & 65.80 & 36.60 & 25.70 & 33.40 & 52.90 & 57.00 & 71.20 \\
    \midrule
    ZTRS (native) & 80.15 & 35.42 & 21.03 & 14.31 & 30.62 & 43.71 & 34.99 & 34.40 \\
    DrivoR (native) & 75.58 & 31.25 & 15.45 & 16.98 & 21.23 & 39.01 & 33.43 & 38.03 \\
    ZTRS + GPT-6.3 Astra & \textbf{93.77} & \textbf{83.74} & 54.65 & 28.91 & \textbf{52.45} & 65.94 & 68.55 & \textbf{78.11} \\
    DrivoR + GPT-6.3 Astra & 92.47 & 82.98 & \textbf{60.90} & \textbf{30.60} & 51.05 & \textbf{70.00} & \textbf{72.61} & 76.61 \\
    \cmidrule{1-9}
    $\Delta$ (vs.\ ZTRS) & +13.61 & +48.32 & +33.62 & +14.60 & +21.83 & +22.23 & +33.56 & +43.71 \\
    $\Delta$ (vs.\ DrivoR) & +16.89 & +51.73 & +45.45 & +13.62 & +29.83 & +30.99 & +39.18 & +38.58 \\
    \bottomrule
  \end{tabular*}
\end{table}

\subsubsection{Persistent Maneuver Context Ablation}
On HUGSIM Pre-challenge 345, we compare a persistent session with a fresh session that receives a summary at each review. With GPT-6.2 Astra and DrivoR fixed, retaining the interaction history raises HD-Score from 59.72 to 63.05 and reduces the number of scenarios with collisions from 133 to 120 (\cref{tab:hugsim-context}). The largest gain occurs on Hard scenarios ($+7.37$ HD), where the agent also makes fewer decisions per scenario (47.7 vs.\ 50.8).

\begin{table}[ht]
  \caption{\textbf{Persistent context on HUGSIM.} We pair GPT-6.2 Astra with DrivoR on the same 345 pre-challenge scenarios. The summary variant passes a summary between decisions. The persistent variant retains the multi-turn interaction history. $\Delta$HD is the persistent score minus the summary score. For reference, native DrivoR scores 32.67 HD with 216 collisions.}
  \label{tab:hugsim-context}
  \centering
  \small
  \setlength{\tabcolsep}{3pt}
  \begin{tabular*}{\linewidth}{@{\extracolsep{\fill}} l rrr rr rr @{}}
    \toprule
    & \multicolumn{3}{c}{\textbf{HD-Score $\uparrow$}} & \multicolumn{2}{c}{\textbf{Collisions $\downarrow$}} & \multicolumn{2}{c}{\textbf{Decisions per scenario}} \\
    \cmidrule(lr){2-4}\cmidrule(lr){5-6}\cmidrule(l){7-8}
    \textbf{Difficulty} & Summary & Persistent & $\Delta$HD & Summary & Persistent & Summary & Persistent \\
    \midrule
    Easy (48)     & 85.65 & 86.58 & +0.93 & 6 & 4 & 61.4 & 56.0 \\
    Medium (127)  & 82.52 & 84.35 & +1.83 & 13 & 11 & 90.3 & 88.0 \\
    Hard (86)     & 36.00 & 43.37 & \textbf{+7.37} & 56 & 50 & 50.8 & 47.7 \\
    Extreme (84)  & 34.71 & 37.57 & +2.86 & 58 & 55 & 31.5 & 31.7 \\
    \midrule
    \textbf{All (345)} & 59.72 & \textbf{63.05} & \textbf{+3.33} & 133 & \textbf{120} & 62.1 & \textbf{59.8} \\
    \bottomrule
  \end{tabular*}
\end{table}

\subsection{Bench2Drive Component Ablation Analysis}
\label{app:ablation}

\paragraph{Stratified subset and protocol.}
We construct a 44-route subset of Bench2Drive by randomly sampling one route from each of the 44 scenario types. The subset spans nine CARLA towns and contains no missing records for any baseline. The 44 sampled route IDs are: 2534, 3410, 27494, 24785, 1833, 24784, 3086, 24211, 27506, 24330, 25381, 25951, 3072, 23687, 23901, 24078, 3564, 3048, 26401, 2881, 28087, 2115, 2082, 2913, 24757, 3457, 3255, 1711, 3520, 27529, 17563, 4669, 28099, 4937, 25358, 28154, 2397, 3905, 14842, 2373, 25928, 3712, 2164, and 3378. We pair GPT-6.3 Astra (medium reasoning effort) with frozen SimLingo and remove one component at a time. The agent-alone variant omits SimLingo. We additionally evaluate GPT-6.2 Astra with and without the six skill cards to examine how their contribution varies with agent capability (\cref{tab:ablation-full}).

\begin{table}[ht]
  \centering
  \caption{\textbf{Full Bench2Drive 44-route ablation results.} All DriveSys$^2$ runs use a 120~s budget per route. Col.\ reports collision routes and total collision events in parentheses. Dec.\ reports mean decisions per route (total decisions across 44 routes). Lost / Gained counts route-level SR regressions and gains relative to the corresponding Full system.}
  \label{tab:ablation-full}
  \small
  \setlength{\tabcolsep}{3.5pt}
  \begin{tabular*}{\linewidth}{@{\extracolsep{\fill}} l r r r r r r c @{}}
    \toprule
    \textbf{Variant} & \textbf{DS $\uparrow$} & \textbf{$\Delta$DS} & \textbf{RC (\%) $\uparrow$} & \textbf{SR (\%) $\uparrow$} & \textbf{Col.\ r (e) $\downarrow$} & \textbf{Dec.\ (tot.)} & \textbf{Lost / Gained} \\
    \midrule
    \multicolumn{8}{@{}l}{\emph{GPT-6.3 Astra (medium)}} \\
    Full DriveSys$^2$ (5 Cam) & 96.19 & -- & 98.58 & \textbf{90.91} (40/44) & \textbf{2} (3) & 108.8 (4,789) & -- \\
    Agent alone (4 Cam) & 90.43 & $-5.76$ & 93.93 & 77.27 (34/44) & 3 (3) & 130.3 (5,734) & 8 / 2 \\
    w/o Partial Sharing & 92.30 & $-3.89$ & 97.60 & 79.55 (35/44) & 5 (5) & 106.4 (4,682) & 5 / 0 \\
    w/o Motion Grounding & 92.22 & $-3.97$ & 97.18 & 79.55 (35/44) & 5 (5) & 124.8 (5,493) & 5 / 0 \\
    w/o Active Perception & 92.35 & $-3.84$ & \textbf{98.93} & 81.82 (36/44) & 7 (9) & 119.9 (5,277) & 5 / 1 \\
    w/o Reactive Reassessment & 95.47 & $-0.72$ & 97.29 & 88.64 (39/44) & \textbf{2} (2) & 114.1 (5,019) & 2 / 1 \\
    w/o Experience-Based Skills & \textbf{96.59} & $+0.40$ & 98.55 & 88.64 (39/44) & \textbf{2} (2) & 122.3 (5,383) & 2 / 1 \\
    \midrule
    \multicolumn{8}{@{}l}{\emph{GPT-6.2 Astra (medium)}} \\
    Full DriveSys$^2$ (5 Cam) & \textbf{94.28} & -- & \textbf{95.65} & 84.09 (37/44) & \textbf{1} (1) & 143.1 (6,295) & -- \\
    w/o Experience-Based Skills & 91.57 & $-2.71$ & 95.51 & 84.09 (37/44) & 5 (5) & 124.0 (5,454) & 4 / 4 \\
    \bottomrule
  \end{tabular*}
\end{table}

\paragraph{Removing sys1 (\emph{Agent alone}).}
Without SimLingo, Astra fails on eight routes that the full system completes successfully. Three involve collisions during turns or right-of-way conflicts (routes 2115, 2913, and 4937). On three others, the agent stalls or runs out of time (route 2881 at 40.8\% RC after 600 decisions, route 4669 at 39.7\% RC after 582 decisions, and route 24784 \texttt{ControlLoss} at 13.7\% RC). The remaining two failures involve non-collision infractions (routes 2397 and 27529). Conversely, Astra alone succeeds on both routes where the full system collides (3410 and 28087).

\paragraph{Removing partial control sharing.}
Restricting Astra to full delegation or full takeover leads to five lost routes and no gains. All five regressions occur at junctions or crossings where the vehicle must coordinate steering and speed in response to other road users. Three end in collisions (routes 2397 \texttt{VanillaNonSignalizedTurn}, 4937 \texttt{SignalizedJunctionRightTurn}, and 28099 \texttt{SignalizedJunctionLeftTurnEnterFlow}). The other two remain incomplete (route 3086 \texttt{CrossingBicycleFlow} at 56.2\% RC and route 4669 \texttt{SignalizedJunctionLeftTurn} at 38.2\% RC).

\paragraph{Removing motion grounding.}
We withhold predicted trajectories, swept vehicle footprints, and explicit feedback on realized motion and tracking errors. Astra still receives SimLingo's proposal, camera history, and the current vehicle state. Of the five lost routes, three involve collisions (2881, 3520, and 28099), one reaches the time limit at 38.21\% completion (4669), and one records a route deviation despite a DS of 100 (23901).

To examine whether the shift in \cref{tab:motion-grounding} occurs within individual routes, we compare the two runs on each of the 35 routes both variants complete successfully. Without motion grounding, the share of moving decisions under full takeover rises on 25 routes, while the share under full delegation falls on 26. Both changes occur on 21 routes. Pooling moving decisions across routes, full takeover rises from 920 of 2,474 decisions to 1,205 of 2,810, while full delegation falls from 600 to 514 decisions.

\paragraph{Removing active perception.}
Removing on-demand visual crops, multi-frame checks, and calibrated geometric measurements yields the largest increase in the number of routes with collisions, from two to seven, despite a mean route completion of 98.93\%. Collisions occur on all five lost routes (2913 \texttt{OppositeVehicleTakingPriority}, 24784 \texttt{ControlLoss}, 25358 \texttt{StaticCutIn}, 26401 \texttt{MergerIntoSlowTrafficV2}, and 28099 \texttt{SignalizedJunctionLeftTurnEnterFlow}).

\paragraph{Removing reactive reassessment.}
We disable all early wakeups. Astra then reviews its plan only at the intervals it schedules ($\Delta t_k$). It collides on route 4937 (\texttt{SignalizedJunctionRightTurn}) and completes 89.3\% of route 24784 (\texttt{ControlLoss}). On route 23687 (\texttt{HighwayExit}), it avoids a minor lane departure, raising DS from 98.71 to 100.00. Astra already shortens $\Delta t_k$ to 0.1--0.2~s during turns, crossings, and recoveries. The net loss of one successful route suggests that these scheduled reviews suffice in most cases, with early wakeups providing a lightweight safeguard against abrupt changes between reviews.

\paragraph{Experience-based skills across model generations.}
On GPT-6.3 Astra, removing the six Bench2Drive skill cards leads to two additional failures (2881, \texttt{NonSignalizedJunctionLeftTurn}, collision, and 23901, \texttt{InterurbanActorFlow}, 93.65 DS) and one additional success (28087, 100.00 vs.\ 60.00 DS). On route 3410 (\texttt{AccidentTwoWays}), the number of collisions decreases from two to one, raising DS from 36.00 to 60.00, although both runs fail. Mean DS increases slightly from 96.19 to 96.59, while the average number of decisions per route rises from 108.8 to 122.3.

For GPT-6.2 Astra, removing the same cards introduces collisions on five routes (1833, 2115, 3905, 27506, and 28087) while avoiding one on route 28099. The agent also completes only 21.45\% of route 24784 (\texttt{ControlLoss}). These experience-based skills thus appear to improve safety primarily for the earlier agent, whereas GPT-6.3 Astra achieves comparable driving performance without them and benefits mainly from reduced decision overhead.

\subsection{Measuring Control Allocation}
\label{sec:counting}

\paragraph{Unit of analysis.} On Bench2Drive, we align each agent decision with the control mode executed at the same frame. Under full delegation, both steering and pedal commands follow the latest SimLingo proposal. We group speed modulation and path override under partial control sharing. On HUGSIM, we count each issued action. Applying a speed cap or target speed to the proposed path counts as partial control sharing.

\begin{table}[h]
  \centering
  \caption{\textbf{Control within each drive.} The three middle columns partition decisions made at $|v|\geq0.1$~m/s. The final column counts episodes with at least one such decision in each of the three modes, in any order. Both agent versions use SimLingo on Bench2Drive and DrivoR on the HUGSIM pre-challenge set.}
  \label{tab:modes}
  \small
  \setlength{\tabcolsep}{5pt}
  \begin{tabular}{@{}llrrrr@{}}
    \toprule
    Platform & Astra & Full delegation & Shared control & Takeover & All three modes \\
    \midrule
    Bench2Drive & 6.2 & 2,290 & 7,788 & 8,058 & 192/220 \\
    Bench2Drive & 6.3 & 3,856 & 6,087 & 5,750 & 193/220 \\
    HUGSIM & 6.2 & 5,869 & 8,335 & 4,850 & 231/345 \\
    HUGSIM & 6.3 & 6,891 & 5,607 & 4,355 & 232/345 \\
    \bottomrule
  \end{tabular}
\end{table}

\paragraph{Decision frequency and exposure.} The interval between agent decisions varies with the demands of the maneuver. Consequently, the fraction of decisions under full delegation may differ from the fraction of driving time spent in this mode. We report both measures (\cref{tab:exposure}), counting the active control mode at each moving control tick from the first agent decision onward. Measured by driving time, full delegation increases from 12.3\% to 24.4\% on Bench2Drive and from 30.4\% to 41.4\% on HUGSIM when switching from GPT-6.2 Astra to GPT-6.3 Astra.

\begin{table}[h]
  \centering
  \caption{\textbf{Full delegation while moving.} Ratios give fully delegated decisions or ticks over the corresponding moving total ($|v|\geq0.1$~m/s unless otherwise indicated). The final two rows report decision shares after matching vehicle speeds within each episode. The last three columns count episodes with a higher, lower, or equal share under GPT-6.3 Astra relative to GPT-6.2 Astra.}
  \label{tab:exposure}
  \small
  \setlength{\tabcolsep}{5pt}
  \begin{tabular}{@{}llrrrrr@{}}
    \toprule
    Benchmark & Analysis & GPT-6.2 Astra & GPT-6.3 Astra & Higher & Lower & Equal \\
    \midrule
    Bench2Drive & Decision & 2,290/18,136 & 3,856/15,693 & 182 & 29 & 9 \\
    HUGSIM & Decision & 5,869/19,054 & 6,891/16,853 & 224 & 102 & 19 \\
    Bench2Drive & Tick & 10,624/86,566 & 18,671/76,511 & 182 & 31 & 7 \\
    HUGSIM & Tick & 9,578/31,516 & 12,234/29,581 & 226 & 101 & 18 \\
    \midrule
    Bench2Drive & Decision, 1~m/s & 2,109/16,956 & 3,615/14,734 & 186 & 25 & 9 \\
    HUGSIM & Decision, 1~m/s & 5,650/17,650 & 6,745/16,135 & 221 & 98 & 26 \\
    \midrule
    Bench2Drive & Speed-matched & 14.86\% & 25.59\% & 175 & 37 & 8 \\
    HUGSIM & Speed-matched & 35.06\% & 41.98\% & 208 & 115 & 22 \\
    \bottomrule
  \end{tabular}
\end{table}

\paragraph{Matching vehicle speeds.} To account for differences in driving speed, we group moving decisions within each episode into 1~m/s speed bins. For a bin containing $n_1$ and $n_2$ decisions in the two runs, we assign both runs a common weight of $\min(n_1,n_2)$ and compute the weighted average of their respective full delegation rates. The two runs overlap in 1,972 episode--speed combinations on Bench2Drive and 1,956 on HUGSIM, with total weights of 10,343 and 11,121, respectively. Every episode contributes. After speed matching, GPT-6.3 Astra continues to delegate more frequently than GPT-6.2 Astra on both Bench2Drive (25.59\% vs.\ 14.86\%) and HUGSIM (41.98\% vs.\ 35.06\%).

\paragraph{Matching on outcome.} On the 171 Bench2Drive routes that both Astra versions complete successfully, the fraction of moving decisions under full delegation increases from 13.2\% (1,891/14,307) to 25.3\% (3,044/12,034). It increases on 141 routes, decreases on 24, and remains unchanged on six. On the 213 HUGSIM pre-challenge scenarios where both versions avoid collisions, the corresponding counts are 148, 59, and six.

\paragraph{Decision intervals across control modes.}
The agent adapts its review frequency to the demands of the maneuver. We measure the elapsed simulation time between consecutive decisions, including reviews triggered earlier than scheduled, and group each interval by the control mode selected at its start. Across both benchmarks and both Astra versions, partial control sharing exhibits the longest mean decision interval, while full takeover exhibits the shortest (\cref{tab:decision-intervals}). With GPT-6.3 Astra, the proportion of 0.5\,s intervals increases from 14.6\% under full takeover to 25.1\% under partial sharing on Bench2Drive, and from 60.6\% to 86.2\% on HUGSIM. This pattern is consistent with the ability of System~1 to respond to changing traffic conditions between agent decisions while retaining responsibility for part of the vehicle's motion.

\begin{table}[H]
  \centering
  \caption{\textbf{Decision intervals across control modes.} We report the mean and distribution (\%) of realized decision intervals while the vehicle is moving ($|v|\geq0.1$~m/s). Each interval is assigned to the control mode selected at its start. Both Astra versions use SimLingo on Bench2Drive and DrivoR on HUGSIM Pre-challenge 345. The available intervals differ with the simulation frequency (20~Hz and 4~Hz, respectively).}
  \label{tab:decision-intervals}
  \small
  \setlength{\tabcolsep}{3pt}
  \begin{tabular*}{\linewidth}{@{\extracolsep{\fill}} l c rrrrr rrr @{}}
    \toprule
    & & \multicolumn{5}{c}{\textbf{Bench2Drive}} & \multicolumn{3}{c}{\textbf{HUGSIM Pre-challenge 345}} \\
    \cmidrule(lr){3-7}\cmidrule(l){8-10}
    \textbf{Control mode} & \textbf{Astra} & \textbf{Mean (s)} & \textbf{0.10--0.15~s} & \textbf{0.20~s} & \textbf{0.25--0.45~s} & \textbf{0.50~s} & \textbf{Mean (s)} & \textbf{0.25~s} & \textbf{0.50~s} \\
    \midrule
    Full delegation & 6.2 & 0.227 & 26.5 & 55.3 & 2.1 & 16.1 & 0.409 & 36.2 & 63.8 \\
                    & 6.3 & 0.239 & 26.6 & 50.8 & 2.8 & 19.8 & 0.446 & 21.7 & 78.3 \\
    \addlinespace[2pt]
    Partial sharing & 6.2 & \textbf{0.258} & 13.7 & 62.3 & 1.0 & \textbf{23.0} & \textbf{0.446} & 21.8 & \textbf{78.2} \\
                    & 6.3 & \textbf{0.261} & 19.8 & 52.4 & 2.7 & \textbf{25.1} & \textbf{0.465} & 13.8 & \textbf{86.2} \\
    \addlinespace[2pt]
    Full takeover   & 6.2 & 0.223 & 16.4 & 70.2 & 1.6 & 11.8 & 0.370 & 52.2 & 47.8 \\
                    & 6.3 & 0.229 & 19.9 & 63.6 & 1.9 & 14.6 & 0.402 & 39.4 & 60.6 \\
    \midrule
    All modes       & 6.2 & 0.239 & 16.5 & 64.9 & 1.4 & 17.1 & 0.415 & 34.0 & 66.0 \\
                    & 6.3 & 0.244 & 21.5 & 56.1 & 2.4 & 19.9 & 0.441 & 23.7 & 76.3 \\
    \bottomrule
  \end{tabular*}
\end{table}

\subsection{Control Sharing in Practice}
\label{sec:route-audit}

\begin{figure}[!ht]
  \centering
  \includegraphics[width=\linewidth]{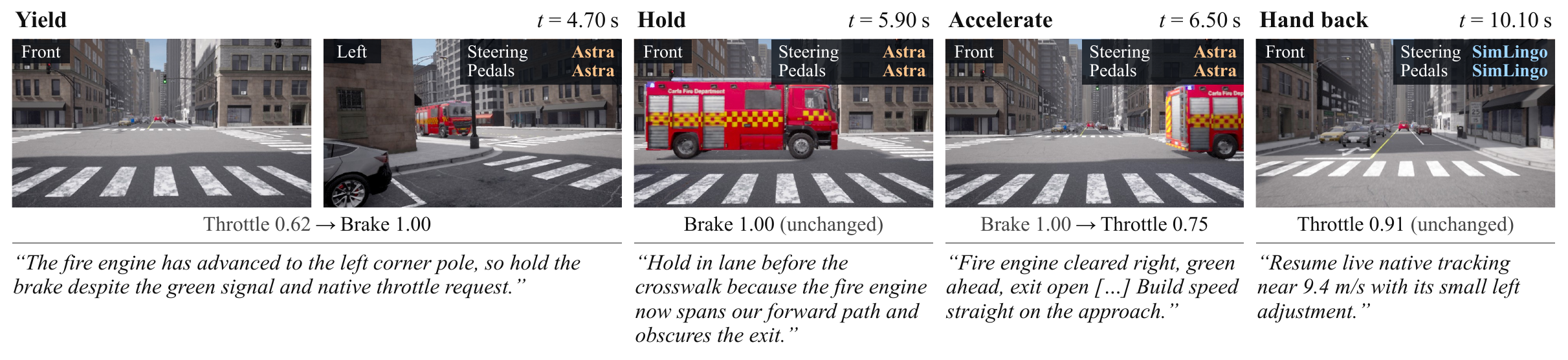}
  \caption{\textbf{Yielding to a fire engine at a green light.} Bench2Drive route~2847, with a driving score of 32.30 for SimLingo alone and 100.00 for DriveSys$^2$ with GPT-6.3 Astra. The first two images show simultaneous front and left views. Arrows indicate changes from SimLingo's proposed commands to the executed controls. Italics show excerpts from Astra's decision log.}
  \label{fig:route-fire-engine}
\end{figure}

\paragraph{Adapting to changing traffic conditions.}
On route~2847, GPT-6.3 Astra intervenes in both directions as the scene evolves (\cref{fig:route-fire-engine}). At 4.70\,s, it overrides SimLingo's throttle request to yield to the approaching fire engine despite the green light. At 5.90\,s, both systems agree on full braking as the fire engine occupies the intersection. Just 0.6\,s later, SimLingo still requests full braking, but Astra observes that the path has cleared and initiates acceleration. By 10.10\,s, it has returned both control channels to SimLingo.

\begin{figure}[!ht]
  \centering
  \includegraphics[width=\linewidth]{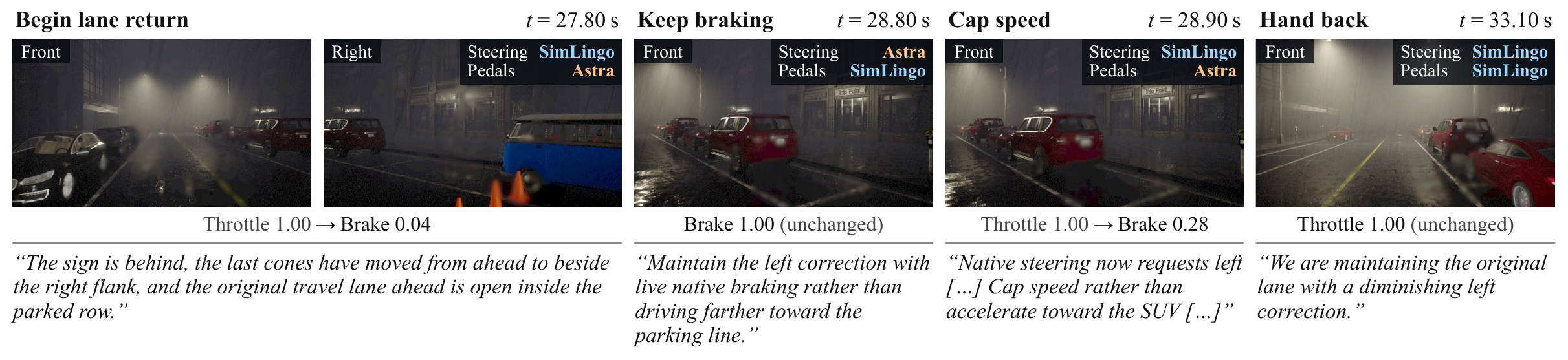}
  \caption{\textbf{Returning to the original lane after passing a construction zone.} Bench2Drive route~1825, with a driving score of 41.31 for SimLingo alone and 100.00 for DriveSys$^2$ with GPT-6.2 Astra. The first two images show simultaneous front and right views. Arrows indicate changes from SimLingo's proposed commands to the executed controls. Italics show excerpts from Astra's decision log.}
  \label{fig:route-lane-return}
\end{figure}

\paragraph{Reallocating control within a maneuver.}
On route~1825, GPT-6.2 Astra receives a new braking proposal from SimLingo as the vehicle returns to its original lane after passing a construction zone (\cref{fig:route-lane-return}). At 28.80\,s, Astra retains SimLingo's braking command while directing steering. Just 0.1\,s later, at 28.90\,s, it returns steering to SimLingo and imposes a speed cap, replacing the proposed full throttle with a brake command of 0.28.

\section{NAVSIM Evaluation Audit}
\label{app:navsim-audit}

\subsection{Evaluation Protocol and Planning Analysis}

\paragraph{Evaluation protocol.}
We evaluate native DrivoR and DriveSys$^2$ with GPT-6.3 Astra on the full navhard split of NAVSIM v2, comprising 450 real observations in Stage~1 and 5,462 synthetic observations in Stage~2. Each observation requires an independent four-second trajectory prediction. Following the official evaluation protocol, we organize the Stage~1 observations into 225 pairs. For each observation, the evaluator multiplies its Stage~1 score by the weighted average of its associated Stage~2 scores. NAVSIM uses a Gaussian kernel to assign greater weight to Stage~2 observations whose initial ego positions lie closer to the endpoint of the submitted Stage~1 trajectory. The Combined EPDMS averages these products within each pair and subsequently across all pairs.

\paragraph{Evaluation metrics.}
The Extended Predictive Driver Model Score (EPDMS) combines four multiplicative criteria with a weighted average of five subscores \citep{navsim}. The multiplicative criteria are no at-fault collisions (NC), drivable area compliance (DAC), driving direction compliance (DDC), and traffic light compliance (TLC). The five subscores are ego progress (EP), time to collision within bounds (TTC), lane keeping (LK), history comfort (HC), and extended comfort (EC). HC measures how smoothly the predicted trajectory continues the vehicle's recent motion, while EC evaluates the consistency of vehicle dynamics over the overlapping portions of consecutive predictions.

\paragraph{Drivable area compliance.}
Among the 450 Stage~1 observations, DriveSys$^2$ receives a zero score on 23 inputs for which DrivoR obtains a nonzero score, while recovering five inputs on which DrivoR scores zero. Of the 23 regressions, 18 arise from drivable area violations, four from at-fault collisions, and one from a driving direction violation.

To determine when these departures occur, we examine the four corners of the ego vehicle throughout each simulated rollout. In 16 of the 18 cases, all four corners remain within the drivable area throughout the first two seconds. In ten cases, they remain within bounds throughout the first three seconds. Thus, more than half of these violations first occur during the final second of the prediction horizon, when the agent has already committed to its trajectory for at least three seconds without receiving execution feedback.

\paragraph{Temporal consistency.}
EC exhibits the largest decline among all nine metrics in both evaluation stages (\cref{tab:navsim}). Relative to DrivoR, DriveSys$^2$ scores 16.44 points lower in Stage~1 and 7.41 points lower in Stage~2. In 173 of the 225 Stage~1 observation pairs, both systems satisfy all four multiplicative criteria on both frames before human penalty filtering. Within this subset, DrivoR passes the EC check on 73.4\% of pairs (127/173), compared with 59.5\% (103/173) for DriveSys$^2$.

This gap shows that even when individual plans meet all four criteria, DriveSys$^2$ produces less consistent motion than DrivoR over the overlapping portions of consecutive plans. The persistent maneuver context described in \cref{sec:context} could help coordinate successive decisions, but the independent planning protocol used here precludes carrying this context across observations.

\subsection{Anomalies in Reactive Traffic Simulation}

\paragraph{Failure mechanism.}
We identify a path extension defect in the official NAVSIM v2.2 devkit (revision \href{https://github.com/autonomousvision/navsim/tree/359c7f72304bfa8273e754224a213d3751bd2340}{\texttt{359c7f7}}). Although the metric cache processor interpolates traffic signal states, the resulting \href{https://github.com/autonomousvision/navsim/blob/359c7f7/navsim/planning/metric_caching/metric_cache.py}{metric cache} does not expose the \texttt{traffic\_light\_status} field queried by the \href{https://github.com/autonomousvision/navsim/blob/359c7f7/navsim/traffic_agents_policies/navsim_IDM_traffic_agents.py}{reactive traffic policy}. This query returns \texttt{None} for all 5,912 evaluation inputs.

The \href{https://github.com/autonomousvision/navsim/blob/359c7f7/navsim/planning/simulation/observation/navsim_idm/navsim_idm_agent_manager.py}{Intelligent Driver Model (IDM) manager} conditions both path extension and stop-line insertion on the availability of this field. Consequently, background vehicles may reach the end of their initial paths without extending them onto subsequent lane segments. The \href{https://github.com/motional/nuplan-devkit/blob/nuplan-devkit-v1.2/nuplan/planning/simulation/observation/idm/idm_agent.py}{IDM position update} then clamps the vehicle's position to the path endpoint while continuing to integrate its velocity. This discrepancy can leave a vehicle stationary despite a positive internal speed, even at the ends of lane segments without traffic signals.

\paragraph{Freeze frequency.}
We consider background vehicles that initially travel faster than 1.5~m/s, undergo IDM integration, and remain visible throughout the four-second rollout. We identify a freeze when a vehicle exhausts its available path, retains an internal speed above 0.1~m/s, and moves less than $10^{-6}$~m in the following simulation step. Each vehicle is counted at most once per input.

\Cref{tab:nav-freezes} summarizes the frequency of vehicle freezes across both evaluation stages. In Stage~1, at least one background vehicle freezes in 216 of 450 observations (48.0\%). Of the 637 recorded freezes, 317 occur within the first second. Among the 233 such occurrences with complete recorded trajectories, the median difference in four-second net displacement between recorded and simulated motion is 25.53~m. In 211 cases (90.6\%), the recorded net displacement exceeds the simulated displacement by at least 5~m.

\begin{table}[!ht]
  \centering
  \caption{\textbf{Background vehicle freezes in NAVSIM v2 with DrivoR ego trajectories.} \emph{Frozen vehicles} reports the fraction of eligible background vehicle occurrences exhibiting a freeze. \emph{Any freeze} and \emph{Lead or nearby} report the fractions of inputs containing at least one frozen vehicle and those in which a frozen vehicle subsequently leads the ego vehicle along its route or comes within 2~m of it, respectively. A vehicle may appear in multiple observations or synthetic branches.}
  \label{tab:nav-freezes}
  \small
  \renewcommand{\arraystretch}{1.22}
  \setlength{\belowrulesep}{0.8ex}
  \setlength{\aboverulesep}{0.55ex}
  \begin{tabular*}{0.70\linewidth}{@{\extracolsep{\fill}}lrrr@{}}
    \toprule
    \textbf{Stage} & \textbf{Frozen vehicles} & \textbf{Any freeze} & \textbf{Lead or nearby} \\
    \midrule
    1 & 637/1,590 (40.1\%) & 216/450 (48.0\%) & 49/450 (10.9\%) \\
    2 & 2,276/15,560 (14.6\%) & 1,075/5,462 (19.7\%) & 128/5,462 (2.3\%) \\
    \bottomrule
  \end{tabular*}
\end{table}

\paragraph{Relevance to ego motion.}
We further examine freezes involving vehicles directly ahead of the ego vehicle. At initialization, we identify the nearest vehicle within 30~m ahead along the ego reference path, requiring a lateral offset of at most 1.75~m and a heading deviation of at most $45^\circ$ from the reference path. We restrict the analysis to initially moving vehicles traveling in the same direction as the ego vehicle (initial heading difference $\leq 45^\circ$).

Over the four-second rollout, 10 of 61 eligible lead vehicle occurrences (16.4\%) exhibit a freeze in Stage~1, compared with 29 of 471 (6.2\%) in Stage~2. All 29 freezes in Stage~2 occur at the first simulation step (0.1~s).

\paragraph{Impact on trajectory evaluation.}
We examine how background vehicle freezes affect trajectory evaluation by intervening on the ten Stage~1 inputs identified above. For each input, we invoke the existing path extension procedure for the affected lead vehicle using an empty traffic signal mapping, while retaining the reactive traffic policy. We verify that both the submitted ego trajectory and its simulated execution remain unchanged.

Extending the lead vehicle's path increases the minimum clearance between the two vehicles by at least 1~m in nine of the ten inputs for both DrivoR and DriveSys$^2$. In one case, DriveSys$^2$ collides with the frozen lead vehicle 2.5~s into the rollout. After path extension, the minimum clearance increases to 4.82~m, and the same trajectory passes both the NC and TTC checks.

Background vehicle freezes can also inflate the ego progress score. NAVSIM measures longitudinal progress along the reference path for both the evaluated trajectory and a cached PDM reference trajectory. It uses the larger of the two penalty-adjusted progress values for normalization. In five inputs, the PDM reference collides with the frozen lead vehicle, reducing its effective progress to zero. In two of these inputs, the evaluated trajectory consequently sets its own normalization baseline. In the remaining three, both trajectories receive zero effective progress, triggering the evaluator's default maximum EP score when the normalization baseline is at most 5~m. Extending the lead vehicle's path eliminates all five reference collisions, reducing EP from 100 to 56.34--83.02 despite identical ego motion.

Replacing only the affected lead vehicle's simulated motion reproduces all observed metric changes. These results show that background traffic anomalies can penalize otherwise collision-free trajectories while inflating progress estimates through the reference used for normalization. Our intervention isolates the effect of path extension without reconstructing the full traffic signal logic. All results in \cref{sec:exp-navsim} follow the unmodified official evaluation protocol.

\end{document}